\documentclass[a4paper,fleqn]{cas-sc}

\usepackage[authoryear,longnamesfirst]{natbib}
\usepackage{times}
\usepackage{listings}
\usepackage{latexsym}
\usepackage{hyperref}
\usepackage{booktabs} 
\usepackage{float}
\usepackage{xcolor}
\usepackage{graphicx}
\usepackage{multirow}
\usepackage{comment}
\usepackage{amssymb}
\usepackage[dvipsnames]{xcolor}
\usepackage{subcaption}
\usepackage{tabularx}
\usepackage[table]{xcolor}
\definecolor{siggreen}{HTML}{DFF0D8}

\usepackage[T1]{fontenc}
\usepackage{array}
\usepackage{booktabs}
\usepackage{enumitem}

\usepackage{subcaption}

\usepackage[T1]{fontenc}

\usepackage[utf8]{inputenc}

\usepackage{microtype}

\usepackage{inconsolata}

\definecolor{sigbetter}{RGB}{0,92,171}
\definecolor{sigworse}{RGB}{213,94,0}

\definecolor{heatbetter}{RGB}{0,158,115}
\definecolor{heatworse}{RGB}{213,94,0}

\newcommand{\legendbetter}{{\setlength{\fboxsep}{0pt}\colorbox{heatbetter!22}{\rule{0pt}{5pt}\hspace{8pt}}}}
\newcommand{\legendworse}{{\setlength{\fboxsep}{0pt}\colorbox{heatworse!22}{\rule{0pt}{5pt}\hspace{8pt}}}}

\newcommand{\gI}[1]{\cellcolor{heatbetter!10}#1}
\newcommand{\gII}[1]{\cellcolor{heatbetter!22}#1}
\newcommand{\gIII}[1]{\cellcolor{heatbetter!32}#1}

\newcommand{\rI}[1]{\cellcolor{heatworse!10}#1}
\newcommand{\rII}[1]{\cellcolor{heatworse!22}#1}
\newcommand{\rIII}[1]{\cellcolor{heatworse!38}#1}

\newcommand{\neutral}[1]{\cellcolor{black!5}#1}

\DeclareUnicodeCharacter{01B0}{u}
\DeclareUnicodeCharacter{01A1}{o}

\usepackage[most]{tcolorbox}
\definecolor{pbback}{HTML}{F5F8F3}   
\definecolor{pbtitle}{HTML}{DDE8D8}  
\definecolor{pbframe}{HTML}{A8C2A0}  
\newtcolorbox{promptbox}[2][]{enhanced, breakable, colback=pbback, colframe=pbframe,
  colbacktitle=pbtitle, coltitle=black, fonttitle=\small\bfseries, boxrule=0.5pt, arc=2pt,
  left=6pt, right=6pt, top=4pt, bottom=4pt, fontupper=\small, title={#2}, #1}
\newcommand{\slot}[1]{$\langle$\textit{#1}$\rangle$}
\newcommand{\tq}[1]{\textquotesingle#1\textquotesingle}
\newcommand{\triple}[3]{\texttt{[subject: \tq{#1}, predicate: \tq{#2}, object: \tq{#3}]}}
\newlength{\turnw}
\AtBeginDocument{\settowidth{\turnw}{\small\textsc{Assistant}}\addtolength{\turnw}{1.2em}}
\newcommand{\turn}[2]{\par\noindent\makebox[\turnw][l]{\textsc{#1}}%
  \parbox[t]{\dimexpr\linewidth-\turnw\relax}{\raggedright #2}\par\smallskip}

\def\tsc#1{\csdef{#1}{\textsc{\lowercase{#1}}\xspace}}
\tsc{WGM}
\tsc{QE}
\tsc{EP}
\tsc{PMS}
\tsc{BEC}
\tsc{DE}

\begin{document}
\let\WriteBookmarks\relax
\def\textpagefraction{.001}

\shorttitle{TailNLG: A Multilingual Benchmark Addressing Verbalization of
Long-Tail Entities}
\shortauthors{L. Draetta et~al.}

\title [mode = title]{TailNLG: A Multilingual Benchmark Addressing Verbalization of Long-Tail Entities}                      

\author[1]{Lia Draetta}[orcid=0009-0004-6479-5882]
\cormark[1]
\ead{lia.draetta@unito.it}

\affiliation[1]{organization={Department of computer Science, University of Turin}, city={Turin}, country={Italy}}

\author[1]{Michael Oliverio}[orcid=0009-0007-3448-2377]
\ead{michael.oliverio@unito.it}

\author[2]{Virginia Ram\'on-Ferrer}[orcid=0009-0009-7197-1676]
\ead{virginia.ramon@upm.es}

\affiliation[2]{organization={Universidad Politécnica de Madrid},
                city={Madrid},
                country={Spain}}

\author[1]{Pier Felice Balestrucci}[orcid=0009-0001-2161-2263]
\ead{pierfelice.balestrucci@unito.it}

\author[1]{Flaviana Corallo}[]
\ead{flaviana.corallo@unito.it}

\author[2]{Carlos Badenes-Olmedo}[orcid=0000-0002-2753-9917]
\ead{carlos.badenes@upm.es}

\author[1]{Alessandro Mazzei}[orcid=0000-0003-3072-0108]
\ead{alessandro.mazzei@unito.it}

\author[3]{Marco Antonio Stranisci}[orcid=0000-0001-9337-7250]
\ead{marcos@itu.dk}

\author[1]{Rossana Damiano}[orcid=0000-0001-9866-2843]
\ead{rossana.damiano@unito.it}

\affiliation[3]{organization={It Universitet København},
                state={Copenhagen}, 
                country={Denmark}}

\cortext[cor1]{Corresponding author}

\begin{abstract}
 Automatic verbalization of structured knowledge is a key task for making knowledge graphs accessible to non-expert users and supporting Retrieval-Augmented Generation systems. Although recent advances in Data-to-Text generation have improved multilingual coverage, little attention has been paid to potential biases in the verbalization of rare entities, frequently known as \textit{long-tail entities}. In this work, we present the first systematic study of long-tail entities in Data-to-Text generation. We introduce TailNLG, a new multilingual benchmark in English, Italian, and Spanish, built from Wikidata and covering entities with varying levels of popularity. We evaluated three different families of large language models in zero-shot and few-shot settings and compared their performance on rare \textit{versus} common entities. Our results show that large language models (LLMs) tend to produce lower-quality verbalizations for data units containing long-tail entities, highlighting the need for benchmarks that cover entities across a diverse range of popularity levels.
\end{abstract}



\begin{keywords}
Data-to-text \sep Long-tail entities \sep Wikidata \sep Benchmark
\end{keywords}

\maketitle

\section{Introduction}

Automatic conversion of structured information into human-readable text is a crucial task for making knowledge accessible to a broad audience \citep{gatt:18}. The information contained in knowledge graphs (KGs), catalogues, and taxonomies is typically accessible only to domain experts, whereas the general public requires it to be expressed in natural language. This need also extends 
to Retrieval-Augmented Generation (RAG) technologies, which leverage textual knowledge bases to improve the safety and accountability of large language models (LLMs) \citep{draetta2025beyond, fan2024survey}.

Despite recent advancements in this field and the growing number of multilingual resources \citep{castro-ferreira-etal-2018-enriching, shimorina-etal-2019-creating, cripwell-etal-2023-2023, oliverio-etal-2025-webnlg, ramon2026spanish}, there is a lack of work aimed at uncovering biases in the verbalization of structured knowledge \citep{blodgett2020language}. Specifically, an important open challenge is to better understand how LLMs handle rare entities, commonly referred to as \textit{long-tail} entities, and whether their performance differs from that on well-known entities. Although it has been demonstrated that LLMs exhibit performance drops when handling rare entities in tasks such as entity linking \citep{boscariol2024evaluation},  representation of factual knowledge \citep{sun-etal-2024-head}, and question answering \citep{hogan2025large}, there is no prior work that provides an in-depth investigation of how different models handle long-tail entities in Data-to-Text generation.

In this work, we tackle this gap by presenting the first systematic study of long-tail entities in Data-to-Text verbalization.
We focus on RDF-to-Text verbalization, as the Resource Description Framework (RDF) is a standard data model for representing information in Knowledge Graphs, encoding data as sets of triples in the form ⟨subject, relation, object⟩. Given a set of triples in RDF format (e.g., ⟨Paul S. Newman, place of birth, Manhattan⟩ and ⟨Paul S. Newman, award received, Inkpot Award⟩), the verbalization task consists of producing a natural-language text that faithfully conveys all the information contained in the input data, without adding any additional information. For example, the triples above can be verbalized as: “Paul S. Newman was born in Manhattan and received the Inkpot Award''.
Recognizing the socio-cultural factors that can determine the rarity of an entity\footnote{An entity in the context of big data sources such as Wikidata is defined as "anything that can be considered, discussed, or observed"} \citep{adams2019counts,stranisci2023world}, we adopt a multilingual approach. Our study introduces \textbf{TailNLG} (Tail Natural Language Generation) \footnote{Full code and Benchmark available at  \url{https://anonymous.4open.science/r/TailNLG-BEBB/README.md}}, a novel multilingual RDF-to-Text benchmark covering three languages (English, Italian, and Spanish). The full dataset contains $1.809$  triple sets extracted from Wikidata \citep{vrandevcic2014wikidata}, including entities from different categories (e.g. Politician, Model, SportsTeam, Monument, City) and spanning varying levels of popularity, from head (most well-known) to long-tail (least well-known) entities. The aim of the study is to assess whether verbalizations (i.e., natural-language texts) derived from Wikidata triples differ in terms of coherence and reliability and to systematically investigate potential biases associated with the frequency of the subject entity, distinguishing between rare (long-tail) and well-represented (head) entities. To this end, we construct a multilingual dataset of manually annotated reference verbalizations, providing high-quality, gold-standard references against which the verbalizations generated by the models can be compared.

Through the creation of TailNLG, our work addresses the following research questions:

\begin{itemize}
    \item \textbf{[RQ1]} Do long-tail entities affect LLM performance in RDF-to-Text generation across languages?
    \item \textbf{[RQ2]} Can in-context learning reduce the performance gap between long-tail and head entities?
\end{itemize}

To this end, three families of LLMs are evaluated on their ability to verbalize sets of triples containing long-tail entities in two settings: (i) to quantify the gap between the verbalization of triples containing long-tail entities and those containing head entities, we compare the two types of outputs within the TailNLG dataset; and (ii) to investigate whether the trends observed in TailNLG also hold for an established resource, we compare the verbalizations produced on TailNLG with those produced on WebNLG \citep{castro-ferreira-etal-2020-2020}, which serves as an independent benchmark.


We assess performance in zero- and few-shot settings using a diverse set of automatic metrics capturing both semantic similarity (BERTScore and BLEURT) and surface-level overlap with the reference texts (BLEU, chrF++, and ROUGE). In addition, we conduct a manual evaluation in which expert annotators assess the faithfulness of the generated sentences, following a widely accepted annotation scheme in Natural Language Generation (NLG) \citep{martinez-etal-2025-semantic}.
%
Our results show that the number of properties available for an entity in Wikidata affects the quality of LLM outputs in the verbalization task, suggesting a systematic bias against long-tail entities. Semantic similarity and overlap-based metrics scores are lower for entities with ten or fewer properties (i.e., rarer entities) and increase steadily as the number of available properties grows. 
The human evaluation further confirms differences in faithfulness and verbalization quality between long-tail and head entities, as well as cross-linguistic differences in how models verbalize triples, with variations in the occurrence of omissions and additions. 
Overall, our findings strongly indicate that LLMs struggle to handle long-tail entities, producing less accurate outputs for them.

These limitations are particularly relevant as LLMs are increasingly used to verbalize, summarize, and enrich knowledge graphs, and, more broadly, to make information accessible to users. If models systematically produce lower-quality or factually inaccurate descriptions of less popular entities, they risk perpetuating existing inequalities in knowledge representation: entities that are already underrepresented may receive less accurate descriptions, further limiting the availability and reliability of information about them. This raises concerns about the extent to which LLM-based systems can provide equitable access to knowledge across entities, regardless of their popularity.

Finally, our results highlight the need for a more reliable framework for evaluating fairness in RDF-to-Text generation, one that contrastively assesses the quality of LLM-generated verbalizations for long-tail versus head entities. They also show that manual evaluation remains an essential complement to automatic metrics for a comprehensive assessment of generated outputs.

\section{Related Work}
\label{sec:related works}
\subsection{Towards a Definition of Long-Tail Knowledge}

While an increasing number of studies have recently investigated how LLMs handle long-tail knowledge, there is still no shared definition of what constitutes the long tail. Generally, Long-tail entities are understood as entities that occur with low frequency across large-scale data sources. In an attempt to investigate the strengths and limitations of LLMs in memorizing factual knowledge, \citet{mallen2023not} use a dataset extracted from Wikidata and define long-tail entities based on the popularity of their corresponding Wikipedia pages. Specifically, they consider monthly Wikipedia page views as a proxy for how frequently an entity is likely to be discussed on the web. \citet{kumar2024automatic} adopt a similar methodology, defining tail entities based on their occurrence in Wikidata relations, i.e., the number of triples in which the target entity appears as the subject node.

\citet{sun-etal-2024-head}, considering multiple knowledge bases, such as DBpedia\footnote{\url{https://www.dbpedia.org/}}, the IMDb\footnote{\url{https://developer.imdb.com/non-commercial-datasets/}} database for movies, \textit{Goodreads} for books, and a snapshot of the Microsoft Academic Graph (MAG) for academic works \cite{sinha2015overview}, use two measures as proxies for entity rarity: \textit{traffic} and \textit{density}. \textit{Traffic} captures user engagement with an entity, using indicators such as views and votes, whereas \textit{density} measures the amount of information associated with an entity, such as the number of facts or authored works.

These works show that, although there is no fully shared definition, the prevailing tendency is to use the number of links or measures of user engagement associated with an entity to determine whether it belongs to the long tail or the head of the distribution.
In addition, recent work has shown that LLMs exhibit a marked decline in performance when processing long-tail inputs  \citep{graciotti2025ke, hogan2025large, li-etal-2024-search, sun-etal-2024-head} and that LLM memorization is highly influenced by the frequency of information in the pretraining data \citep{kandpal2023large}. 
Several task-specific evaluations further confirm this pattern.
\citet{boscariol2024evaluation} find that entity linking is particularly difficult for rare entities when comparing various LLMs with ReLiK \citep{orlando2024relik}, a state-of-the-art (SoTA) entity linking and relation extraction system. GRADES, an evaluation framework for graph-based question answering  \citep{draetta2025beyond}, shows that SoTA models struggle with rare entities at multiple stages; in particular, verbalization suffers from limited semantic understanding of long-tail entities. In knowledge extraction, \citet{graciotti2025ke} introduce KEMISTO, a benchmark centered on low-popularity entities, and demonstrate that LLMs perform significantly worse on it and exhibit systematically biased failures.
A similar pattern emerges in question answering: using a benchmark spanning head, torso, and tail entities, \citet{sun-etal-2024-head} show that accuracy consistently declines as entity frequency decreases, confirming that limited training exposure hampers LLMs'  knowledge of long-tail entities.

Despite increasing attention to long-tail evaluation, no existing work specifically examines how well LLMs verbalize information when required to handle rare entities.
\subsection{Structured Data Verbalization}
Structured data verbalization, also known as data-to-Text generation, refers to the task of generating natural language text from structured data. Structured data can take various forms, including graphs, tables, and key-value structures. Among these, knowledge graphs provide a particularly relevant setting for studying data verbalization, as they represent factual knowledge through structured relations between entities. Their structured representation also makes knowledge graphs particularly suitable for integration with approaches such as RAG, where the explicit representation of entities and their relations can facilitate efficient retrieval and linking of relevant information \cite{peng2025graph}. In this work, we focus on Wikidata \cite{vrandevcic2014wikidata}, a free and open knowledge base that represents knowledge in RDF format, and therefore investigate the verbalization of structured data within this representation.

The task of verbalizing RDF triples has evolved substantially, driven both by template-based NLG systems and more recent neural approaches. Early work focused on hand-crafted or automatically induced templates, which provided high precision and strong control over the output,
but suffered from limited scalability and reduced the ability to generalize beyond predefined patterns \citep{duma2013generating}.
With the advent of neural encoder–decoder architectures, particularly LSTM-based triple encoders and later transformer models, RDF-to-Text generation became considerably more flexible, enabling fluent and information-rich verbalizations that better capture lexical and syntactic variation \citep{distiawan2018gtr, oliverio2024dipinfo}. Nevertheless, challenges related to factual consistency and robustness to unseen entities have motivated a series of enhancements to transformer-based systems. For example, integrating 
reward signals derived from information-extraction models has been shown to improve factual accuracy \citep{gao2021rdf}, while leveraging large external corpora, pre-training noise processes, and data augmentation strategies leads to more resilient generalization, particularly in low-resource or zero-shot scenarios \citep{montella2020denoising, zhang2023enhancing}.

To support the systematic development and evaluation of this task, the WebNLG benchmark has emerged as one of the primary datasets for RDF-to-Text, providing multiple versions, multilingual extensions, and low-resource configurations that have enabled extensive comparative studies across approaches and languages \citep{gardent2017webnlg, webnlg-2020-international}.

\section{The TailNLG Benchmark}
\label{sec:benchmark}

In this section, we introduce \textsc{TailNLG}, the first dataset specifically designed for long-tail verbalization. 
Inspired by \citet{gardent2017webnlg}, we created the TailNLG benchmark following the same procedure employed by its authors,
from the entity extraction strategy to verbalization, with the aim of facilitating the use of data by adhering to a standard structure.
Developing the benchmark in three languages adds another layer of complexity, as rare entities may not be consistently represented across multilingual resources. 

\subsection{Wikidata: the Knowledge Source}
In constructing the TailNLG dataset, our aim is to select a high-quality knowledge source that is widely used in graph-based approaches to enhance LLM performance through the provision of additional factual knowledge. Furthermore, given that TailNLG covers three languages, we require a sufficiently large data source with a comparable distribution of entities across different levels of rarity in each language. This ensures a consistent basis for investigating long-tail knowledge across languages. 

\begin{figure}
    \centering
    \includegraphics[width=0.6\linewidth]{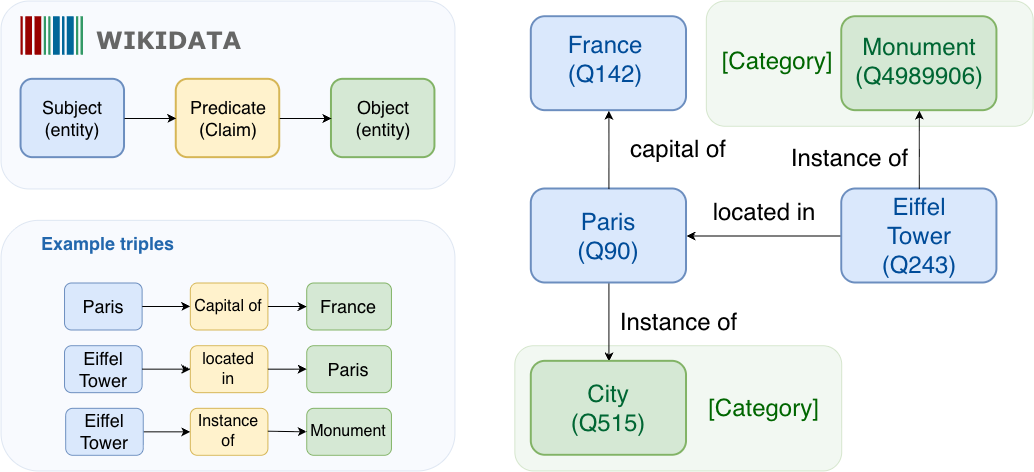}
    \caption{An example of the Wikidata structure. Subject entities (blue) are linked to object entities (green) through claims (yellow). This relation creates a triple with the structure (subject, predicate, object).
}
    \label{fig:wikidata_structure}
\end{figure}

For these reasons, we leverage Wikidata \citep{vrandevcic2014wikidata}, which is a free, collaboratively edited knowledge base that provides structured, machine-readable data. Its knowledge is organized as a large graph of \textit{entities}, each identified by a unique ID (e.g., Q90 for Paris), which can be typed into general categories such as cities, politicians, or monuments through the ``instance of'' relation. Facts about entities are encoded as \textit{claims}, i.e., statements structured as triples of the form \texttt{(subject, property, value)}, where the value can be either a literal (a number, date, or string) or another entity. This latter case allows entities to be directly linked to one another, so that the overall collection of claims forms a densely interconnected knowledge graph rather than a set of isolated records.
An example of how data are stored in Wikidata is shown in Figure \ref{fig:wikidata_structure}: each entity (e.g., Paris) is associated with a unique identifier (e.g., Q90), linked to its corresponding category (e.g., city) and connected to other entities through different claims (e.g., capital of).

\subsection{Entity Selection}
\label{sec:entity_selection}
Although there is not yet a widely accepted and unambiguous definition of long-tail entities \citep{jiang-joshi-2024-cpopqa,boscariol2024evaluation,kumar2024automatic}, following \citet{sun-etal-2024-head} we took into consideration two main criteria in defining long-tail entities: (i) the number of claims  linked to a certain entity and (ii) the number of Wikipedia pages an entity has. 
Firstly, we set a threshold based on the number of claims linked to each entity. As noted by \citet{kumar2024automatic}, large-scale resources such as Wikidata typically follow a Zipf-like distribution, where a small number of entities are associated with many claims while the vast majority are associated with few. 
To be consistent with previous resources, we followed the extraction methodology proposed by \citet{gardent2017creating} by selecting the same entity categories. Based on a subset of $20,000$ entities for each category (full list of categories in Appendix \ref{app:tailnlg_statistics} in Table \ref{tab:category_stats})
, we define the long-tail threshold using a Pareto cut-off, computing the minimum number of claims required for an entity to fall within the top $20$\% of entities that account for $80$\% of all claims (the head). Entities below this threshold are classified as long-tail. Since claim distributions differ across categories, we compute the cut-off separately for each category.

\begin{figure}[]
    \centering
    \begin{subfigure}[t]{0.48\textwidth}
        \centering
        \includegraphics[width=\linewidth]{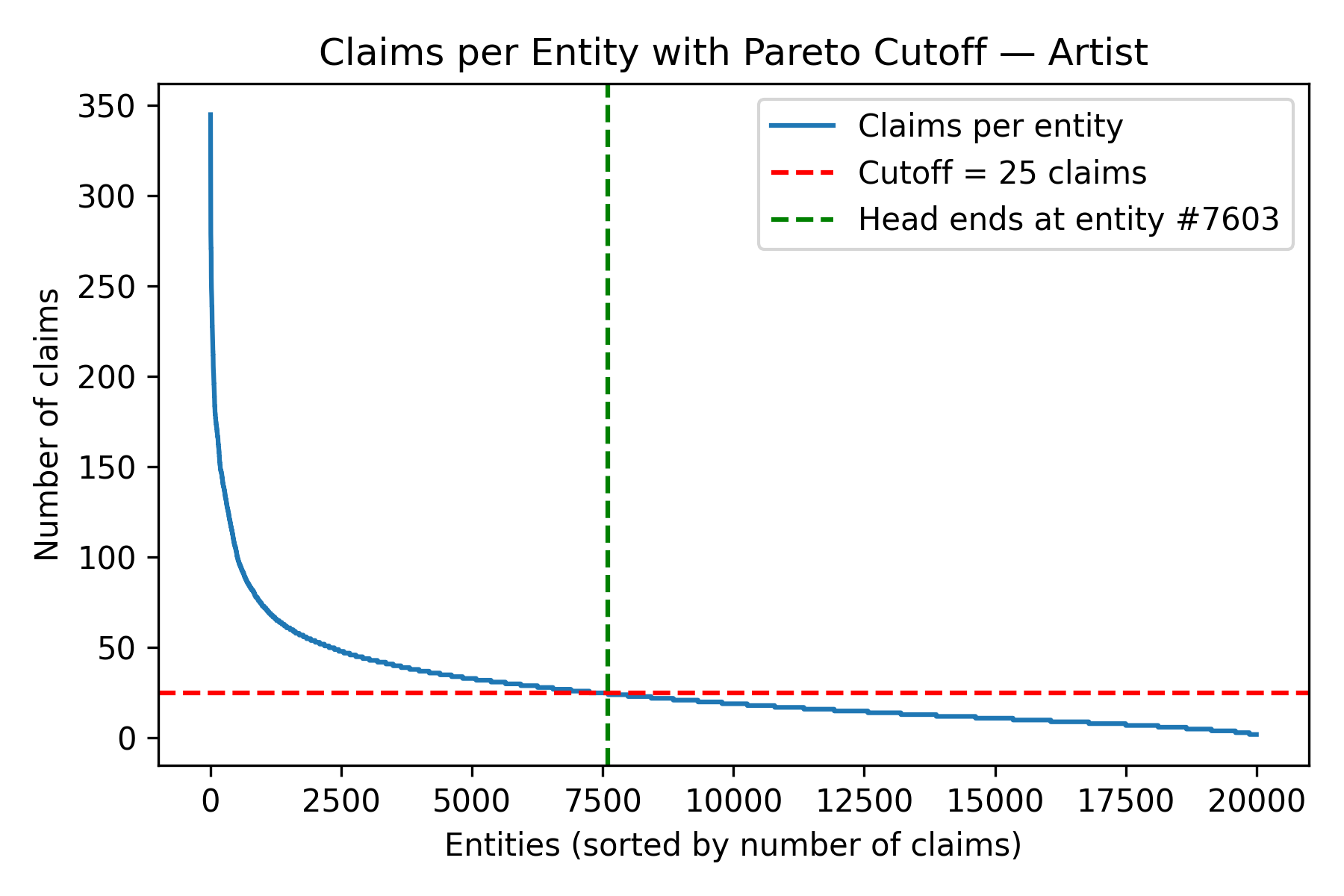}
        \caption{Claims per entity in the category \textit{Artist}, with the Pareto cut-off (red) and the head--tail threshold (green).}
        \label{fig:pareto_Artist}
    \end{subfigure}\hfill
    \begin{subfigure}[t]{0.48\textwidth}
        \centering
        \includegraphics[width=\linewidth]{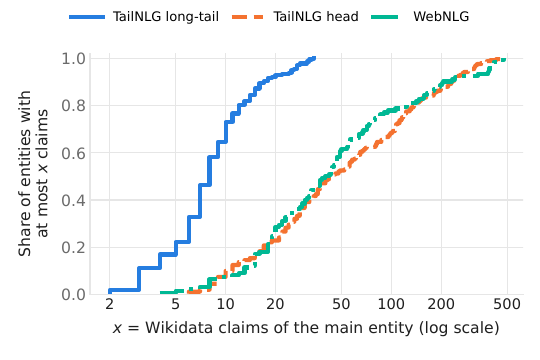}
        \caption{Share of entities with at most $x$ claims (log scale) in TailNLG and WebNLG.}
        \label{fig:claims-distribution}
    \end{subfigure}
    \caption{Distribution of Wikidata claims. (a) A small number of entities are associated with many claims, while the majority (long-tail) are associated with few. (b) TailNLG long-tail ($n=359$) and head ($n=240$) entities and WebNLG main entities ($n=122$).}
    \label{fig:claims}
\end{figure}

%
Figure \ref{fig:pareto_Artist} shows an example of the threshold for the category Artists: a small number of entities exhibit a very high number of claims, while the vast majority fall into a long-tail distribution. The red line indicates the Pareto cut-off (in terms of number of claims), and the green line marks the separation between head and long-tail entities.
To further refine the set of long-tail entities below the Pareto cut-off, we additionally filter those that have a Wikipedia page only in one of the three target languages (e.g., entities with a Wikipedia page in English but not in Italian and Spanish).

In summary, we categorize entities into: (i) \textbf{Long-tail entities}, whose number of claims falls below the Pareto cut-off, such as \textit{Doğan Güzel} (Q268285), a Turkish cartoonist; and (ii) \textbf{Head entities}, whose number of claims exceeds the Pareto cut-off, such as \textit{London} (Q84) or \textit{Google} (Q95).

%

Another strength of TailNLG is its coverage of a broad range of entity popularity levels, which are not explicitly accounted for in WebNLG, one of the most widely used benchmarks in the RDF-to-Text verbalization literature \citep{osuji2024systematic}. 
Figure~\ref{fig:claims-distribution} compares the number of Wikidata claims associated with the main entities in TailNLG and those in the WebNLG test set (mapped to Wikidata as described in Appendix~\ref{app:webnlg-claims}). The analysis shows that WebNLG entities exhibit a popularity profile similar to that of head entities in TailNLG, with median numbers of $41$ and $44.5$ claims, respectively. In contrast, only $7$\% of WebNLG entities have as few claims as the median long-tail entity in TailNLG ($8$ claims). These findings highlight the added value of TailNLG, which covers a substantially broader spectrum of entity popularity than established benchmarks such as WebNLG.

\begin{figure}[]
    \centering
    \includegraphics[width=1\textwidth]{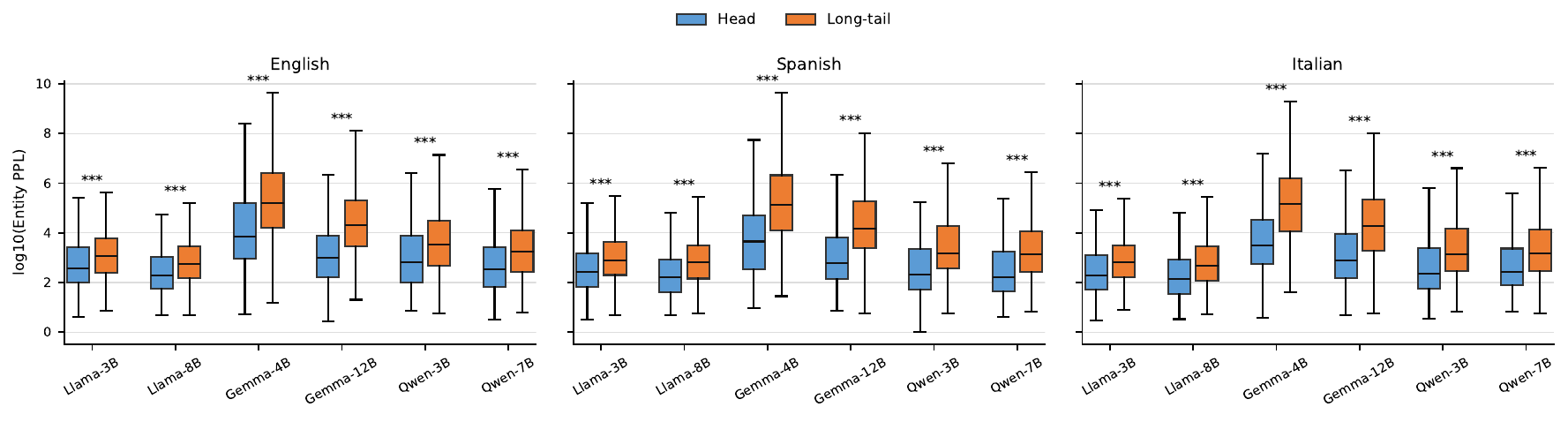}
    \caption{Perplexity of the main entity for head and long-tail data units, by language ($\log_{10}$ scale). Boxes show the interquartile range and the median. ***: two-sided Mann--Whitney U test, $p<0.001$ after Holm correction across the six models within each language.}
    \label{fig:input-ppl}
\end{figure}

Since there is no shared definition of long-tail knowledge, we verify that the entities we classify as long-tail are indeed less familiar to the models. To this end, we compute each model's perplexity on the name of the main entity (entity perplexity) within the zero-shot prompt leveraging all six LLMs used for generation (Appendix~\ref{app:ppl_computation}). Lower perplexity indicates that the entity is more familiar to the model, which we interpret as a proxy for exposure during pre-training. For all six models, long-tail entities obtain a significantly higher entity perplexity than head entities (Figure~\ref{fig:input-ppl}).
A consistent trend can be observed across all three languages: long-tail entities systematically exhibit higher perplexity values across all models, with statistically significant differences in every case. This finding provides further evidence of the reliability of the proposed dataset, as the perplexity analysis independently corroborates the distinctive characteristics of long-tail entities. In particular, the consistently higher perplexity suggests that these entities represent a greater challenge for language models, reinforcing the validity of the dataset's categorization. 

\subsection{Triples Extraction}
\label{sec:triples_extraction}
Once the sets of long-tail and head entities were defined, the next step was to extract data units for each entity. 
We define a data unit as a set of RDF triples, each consisting of a subject, a predicate, and an object (e.g., Jet Li, place of birth, Beijing). To obtain diverse data units that vary in relation to  type and size, and following \citet{perez-beltrachini-etal-2016-building}, we extracted data according to two different criteria: (i) triple relation types and (ii) data unit size.

\begin{figure}[]
    \centering
    \includegraphics[width=0.7\linewidth]{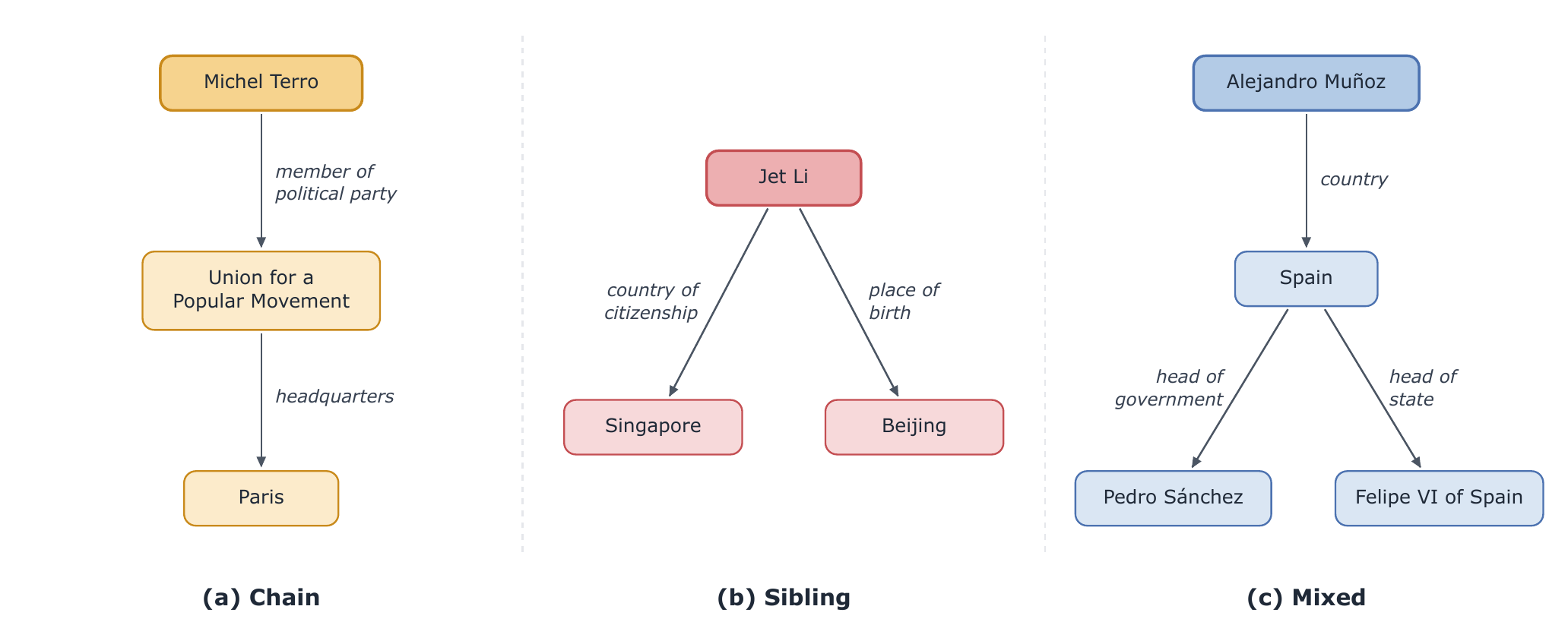}
    \caption{Examples of Chain, Sibling and Mixed triple configurations}
    \label{fig:configurations}
\end{figure}

Primarily, in order to have data units with different formats and semantic structures, we extracted data units with different relational configurations: \texttt{Chain}, where the object of one triple serves as the subject of another; \texttt{Sibling}, where the triples share the same subject; and \texttt{Mixed}, where the data unit contains both sibling and chain relations. Some examples are presented in Figure \ref{fig:configurations}.

Secondly, aiming to compare how LLMs handle different numbers of triples, and following \cite{gardent2017creating}, we also extracted data units of different sizes, ranging from $1$ to $6$ triples. Data units of size $1$ contain a single triple, whereas data units of size $6$ contain six triples.
\\

In detail, for each Wikidata entity ID (QID), we automatically extracted, via a SPARQL query from Wikidata, a set of 10 data units per entity in each of the three languages. Since not all triples were available across all languages, we further filtered the data units by selecting only those for which triples existed in every language, thereby ensuring cross-lingual alignment and resulting in a set of parallel data units, as exemplified below:

\begin{quote}
\footnotesize
\textbf{EN:} \texttt{[Paul S. Newman, place of birth, Manhattan], [Paul S. Newman, award received, Inkpot Award]}\\
\textbf{ES:} \texttt{[Paul S. Newman, lugar de nacimiento, Manhattan], [Paul S. Newman, premio recibido, Premio Inkpot]} \\
\textbf{IT:} \texttt{[Paul S. Newman, luogo di nascita, Manhattan], [Paul S. Newman, premio ricevuto, Premio Inkpot]}
\end{quote}


\subsection{Verbalization}
To build the benchmark, our aim was to produce \texttt{<Data\_Unit, Verbalization>} pairs for every data unit in each language. Unlike previous releases of RDF-to-Text benchmarks for languages other than English \citep{ramon2026spanish, oliverio-etal-2025-webnlg, draetta2026who, song-etal-2025-multilingual-verbalisation}, one of the novelties of the TailNLG benchmark is that it consists entirely of gold-standard examples, manually verbalized from the extracted sets of triples.
The verbalization process was carried out by researchers with expertise in NLP and NLG who were native speakers of one of the three target languages. All annotators were also proficient in at least two languages, enabling cross-lingual validation. They were instructed to verbalize the triples as naturally as possible, producing grammatically correct and fluent sentences while following guidelines designed to promote naturalness and ensure data homogeneity. All guidelines are reported in Appendix \ref{sec:verbalizion guidelines}.
Annotators could skip a data unit if they judged it incorrect or incomplete. After verbalization, a validation phase followed in which annotators cross-checked each other's output, confirming or revising the initial sentences (full guidelines in Appendix \ref{sec:validation}). 
Ambiguous cases were discussed collectively before a final decision was made.
The manual verbalization produced a total of $603$ data units per language, for a total of $1809$ inputs in the three languages.

\section{Methodology}
\label{sec:methodology}
To study multilingual RDF-to-Text verbalization, we leverage three families of open SoTA multilingual instruction-tuned models, each evaluated at two comparable sizes: Llama-3.2-3B-Instruct, Llama-3.1-8B-Instruct, Qwen2.5-3B-Instruct, Qwen2.5-7B-Instruct, Gemma-3-4B-IT, and Gemma-3-12B-IT (full details of the LLMs are available in Appendix \ref{app:experimental_setup}).

Since the Wikidata sample was extracted in June–July 2025, the long-tail/head distinction is based on the number of claims associated with each entity at that time. For this reason, we selected models whose training data cutoffs predate the extraction period. Using more recent models would make this proxy less reliable, as Wikidata and the web continue to grow over time: some entities classified as tail entities at the time of extraction may no longer be considered as such, and models trained after the extraction may have been exposed to them more extensively. This consideration is particularly relevant given that Wikidata is frequently updated, both in terms of the number of entities and the number of claims. For example, since the beginning of 2026 alone, 50 status updates have been published\footnote{https:\/\/www.wikidata.org/wiki/Wikidata:Status\_updates}.

Note that we decided to focus on these model families because they are multilingual, widely used, well established in the literature, openly available, and offered in moderate parameter ranges that enable efficient and reproducible experimentation. 


\subsection{Experimental Setup}
\label{sec:experimental-setup}

Given a set of RDF-style triples \texttt{(subject, predicate, object)}, each model is prompted to produce a single-paragraph natural-language description in English, Spanish, or Italian.
We run experiments on two datasets: (i) TailNLG, to analyze performance on data units containing long-tail entities, and (ii) the English \citep{castro-ferreira-etal-2020-2020}, Spanish \citep{ramon2026spanish}, and Italian \citep{oliverio-etal-2025-webnlg} WebNLG test set, used as an independent benchmark to test whether the trends observed on TailNLG also hold on an established resource.

Experiments were conducted under two prompting settings: zero-shot and few-shot. We first leverage the zero-shot design to assess the model's default behavior while minimizing the influence of external context (RQ1). The few-shot setting tests whether in-context examples affect the outputs and, in particular, whether they can reduce the long-tail vs head gap (RQ2). As few-shot examples, we use two triple--verbalization pairs per language, both with three triples: one describing a long-tail entity and one describing a head entity. The examples are taken from TailNLG and excluded from the evaluation, which is therefore carried out on $599$ data units per language\footnote{Four data units were set aside as candidate in-context examples and excluded from the evaluation.}. Prompts are written in the target language (full prompts and examples are reported in Appendix~\ref{sec:prompts}).

For each input, we generate three candidate verbalizations with temperature sampling (temperature $=0.7$), bounded by a fixed maximum length (max\_new\_tokens $=256$). A post-processing step extracts the final verbalization and removes the delimiters and instructional markers requested in the prompt.
For the analyses, we evaluate one of the three generations, drawn at random with a fixed seed. The same draw is used for all models and prompting settings.\footnote{The tables and figures of the paper recomputed on the mean and on the best of the three generations are available in the repository: \url{https://anonymous.4open.science/r/TailNLG-BEBB/evaluation/analysis_output/aggregations/generation_aggregations.md}; they lead to the same conclusions.}
Each TailNLG data unit has a single gold reference, whereas WebNLG data units may have several. To keep the two settings comparable, each WebNLG output is scored against one random reference, as done by \citet{mille-etal-2024-2024}.


\subsection{Automatic Evaluation}
\label{sec:evaluation}
For the automatic evaluation, we adopt reference-based metrics, covering two dimensions: semantic and surface-level similarity.
To evaluate semantic similarity, we use BERTScore \citep{zhang2019bertscore}, in its rescaled version (B$_r$), computed with a multilingual BERT model\footnote{\url{https://huggingface.co/google-bert/bert-base-multilingual-cased}}. We also adopt BLEURT-20 (BLEURT) \citep{sellam-etal-2020-bleurt}, a multilingual learned metric fine-tuned to predict human quality judgments. To evaluate surface-level similarity, we adopt BLEU \citep{papineni2002bleu}, chrF++ \citep{popovic2017chrf++}, and ROUGE$_L$ (RL) \citep{lin2004rouge}. All metrics are computed for each candidate--reference pair and then averaged\footnote{BERTScore with \texttt{\href{https://pypi.org/project/bert-score/}{bert-score}}, BLEURT-20 with \texttt{\href{https://pypi.org/project/bleurt-pytorch/}{bleurt-pytorch}}, BLEU and chrF++ with \texttt{\href{https://pypi.org/project/evaluate/}{evaluate}}, ROUGE$_L$ with \texttt{\href{https://pypi.org/project/rouge-score/}{rouge-score}}.}.

Verbalizations of data units containing long-tail and head entities are compared with two-sided Mann–Whitney U tests \citep{fagerland2009wilcoxon} since the two groups are unpaired, while zero-shot and few-shot outputs, which are paired by data unit, are compared with two-sided Wilcoxon signed-rank tests. To test whether few-shot prompting decreases the gap between the two groups, we compute for each data unit the improvement from zero-shot to few-shot and compare the improvements of long-tail and head data units with a two-sided Mann–Whitney U test. To relate scores to entity popularity, we compute Spearman correlations between the number of Wikidata claims of the data unit main entity and each metric. To avoid the influence of language and number of triples, correlations are stratified by language and number of triples (1, 2, 3, 4+): values are ranked within each stratum and then pooled. Confidence intervals and $p$-values are obtained with a bootstrap clustered by data unit (by main entity for WebNLG, where several data units share the same entity). Holm's correction \citep{holm:79} is applied within each family of hypotheses. 
A difference is considered statistically significant when the Holm-adjusted $p$-value is below $0.05$.

\subsection{Human Evaluation}
\label{sec:human-eval}

To gain a better understanding of the differences between long-tail and head entities, we conduct a human evaluation to assess the faithfulness of the generated verbalizations to their corresponding input triples. Since annotating the outputs of all models would be too costly, we focus on Gemma-12B (Paragraph \ref{par:human_eval}) using the same generation drawn for the automatic evaluation. To capture the differences between long-tail and head entities, the evaluation sample was constructed by selecting entities from the two extremes of the popularity distribution: verbalizations containing ``super'' long-tail entities (with at most $7$ claims) and ``super'' head entities (with at least $32$ claims). For each group, we randomly select $20$ data units for each size from one to three triples, for a total of $120$ data units, so that differences between the groups cannot be due to input size. Data units with more than 3 triples are excluded, as none of them belongs to the top quartile. For each of the $120$ data units, expert annotators rate the verbalization generated in English, Spanish, and Italian, comparing it with the input triples.

Similarly to \citet{martinez-etal-2025-semantic}, annotators rate each output for precision (\textit{How much information from the text can you find in the table?}) and recall (\textit{How much information from the table can you find in the text?}) on a five-point scale (None, Few, Half, Most, All). Full guidelines are reported in Appendix \ref{app:human_eval}. Scores are rescaled to $[0,1]$ and averaged over annotators. F$_1$ is the harmonic mean of precision and recall. Annotators see only the input triples and the generated text, while the reference, the entity group, and the number of claims are hidden, and items are presented in random order. The Italian outputs are annotated by two native speakers of Italian, both authors of this paper with expertise in NLG. The same two annotators, who are highly proficient in English, also annotate the English outputs. The Spanish outputs are annotated by a native speaker who is an author of this paper with expertise in NLG and by a second native speaker trained on the task. Agreement is measured with Cohen's $\kappa$ on the items rated by both annotators. Long-tail and head data units are compared with two-sided Mann--Whitney U tests, Holm-corrected across precision, recall, and F$_1$ within each language (and across the three input sizes for the comparisons by number of triples). The complete annotation guidelines are provided in Appendix~\ref{app:human_eval}.

\section{Results}
\label{sec:Result}

\begin{table*}[]
\centering
\scriptsize
\setlength{\tabcolsep}{3pt}
\renewcommand{\arraystretch}{0.90}
\begin{tabular}{llccccc}
\toprule
Type & Lang & B$_r$ $\uparrow$ & BLEURT $\uparrow$ & BLEU $\uparrow$ & chrF++ $\uparrow$ & RL $\uparrow$ \\
\midrule
\multicolumn{7}{c}{\textbf{Llama-8B}} \\
\midrule
Long & en & $0.63${\tiny$\,\pm$0.15} & $0.75${\tiny$\,\pm$0.10} & $0.30${\tiny$\,\pm$0.26} & $67.58${\tiny$\,\pm$15.53} & $0.62${\tiny$\,\pm$0.18} \\
Head & en & \gIII{$\mathbf{0.68}^{**}${\tiny$\,\pm$0.15}} & \gII{$0.77${\tiny$\,\pm$0.09}} & \gIII{$0.34${\tiny$\,\pm$0.27}} & \gII{$69.76${\tiny$\,\pm$16.17}} & \gII{$0.65${\tiny$\,\pm$0.19}} \\
\midrule[0.1pt]
Long & es & $0.56${\tiny$\,\pm$0.15} & $0.66${\tiny$\,\pm$0.13} & $0.22${\tiny$\,\pm$0.21} & $60.31${\tiny$\,\pm$13.34} & $0.54${\tiny$\,\pm$0.19} \\
Head & es & \gIII{$\mathbf{0.65}^{***}${\tiny$\,\pm$0.15}} & \gIII{$\mathbf{0.72}^{***}${\tiny$\,\pm$0.13}} & \gIII{$\mathbf{0.30}^{**}${\tiny$\,\pm$0.26}} & \gIII{$\mathbf{65.31}^{***}${\tiny$\,\pm$15.58}} & \gIII{$\mathbf{0.61}^{***}${\tiny$\,\pm$0.18}} \\
\midrule[0.1pt]
Long & it & $0.38${\tiny$\,\pm$0.30} & $0.54${\tiny$\,\pm$0.25} & $0.11${\tiny$\,\pm$0.22} & $47.34${\tiny$\,\pm$20.53} & $0.49${\tiny$\,\pm$0.20} \\
Head & it & \gIII{$0.41${\tiny$\,\pm$0.28}} & \gII{$0.56${\tiny$\,\pm$0.24}} & \gIII{$0.13${\tiny$\,\pm$0.21}} & \gIII{$50.38${\tiny$\,\pm$19.25}} & \gII{$0.50${\tiny$\,\pm$0.18}} \\
\midrule
\multicolumn{7}{c}{\textbf{Gemma-12B}} \\
\midrule
Long & en & $0.63${\tiny$\,\pm$0.15} & $0.76${\tiny$\,\pm$0.09} & $0.28${\tiny$\,\pm$0.25} & $66.96${\tiny$\,\pm$15.17} & $0.62${\tiny$\,\pm$0.19} \\
Head & en & \gIII{$\mathbf{0.68}^{**}${\tiny$\,\pm$0.14}} & \gII{$0.78${\tiny$\,\pm$0.09}} & \gIII{$\mathbf{0.34}^{*}${\tiny$\,\pm$0.26}} & \gII{$69.83${\tiny$\,\pm$15.76}} & \gIII{$0.65${\tiny$\,\pm$0.18}} \\
\midrule[0.1pt]
Long & es & $0.68${\tiny$\,\pm$0.16} & $0.79${\tiny$\,\pm$0.11} & $0.30${\tiny$\,\pm$0.26} & $67.41${\tiny$\,\pm$14.33} & $0.59${\tiny$\,\pm$0.20} \\
Head & es & \gII{$\mathbf{0.71}^{*}${\tiny$\,\pm$0.15}} & \gI{$0.79${\tiny$\,\pm$0.11}} & \gIII{$0.34${\tiny$\,\pm$0.28}} & \gI{$68.65${\tiny$\,\pm$15.09}} & \gIII{$0.62${\tiny$\,\pm$0.20}} \\
\midrule[0.1pt]
Long & it & $0.62${\tiny$\,\pm$0.14} & $0.81${\tiny$\,\pm$0.10} & $0.26${\tiny$\,\pm$0.26} & $66.13${\tiny$\,\pm$15.27} & $0.58${\tiny$\,\pm$0.20} \\
Head & it & \gII{$\mathbf{0.65}^{*}${\tiny$\,\pm$0.13}} & \rI{$0.80${\tiny$\,\pm$0.11}} & \rII{$0.26${\tiny$\,\pm$0.24}} & \rI{$65.21${\tiny$\,\pm$14.78}} & \gI{$0.59${\tiny$\,\pm$0.18}} \\
\midrule
\multicolumn{7}{c}{\textbf{Qwen-7B}} \\
\midrule
Long & en & $0.66${\tiny$\,\pm$0.16} & $0.77${\tiny$\,\pm$0.10} & $0.30${\tiny$\,\pm$0.26} & $68.17${\tiny$\,\pm$15.48} & $0.63${\tiny$\,\pm$0.19} \\
Head & en & \gIII{$\mathbf{0.71}^{***}${\tiny$\,\pm$0.14}} & \gII{$0.79${\tiny$\,\pm$0.08}} & \gIII{$0.36${\tiny$\,\pm$0.29}} & \gII{$71.31${\tiny$\,\pm$16.16}} & \gIII{$0.67${\tiny$\,\pm$0.19}} \\
\midrule[0.1pt]
Long & es & $0.58${\tiny$\,\pm$0.17} & $0.72${\tiny$\,\pm$0.13} & $0.23${\tiny$\,\pm$0.23} & $61.78${\tiny$\,\pm$14.14} & $0.57${\tiny$\,\pm$0.19} \\
Head & es & \gIII{$\mathbf{0.62}^{*}${\tiny$\,\pm$0.16}} & \gII{$0.73${\tiny$\,\pm$0.13}} & \gIII{$0.28${\tiny$\,\pm$0.25}} & \gII{$64.18${\tiny$\,\pm$15.46}} & \gIII{$0.61${\tiny$\,\pm$0.20}} \\
\midrule[0.1pt]
Long & it & $0.44${\tiny$\,\pm$0.25} & $0.57${\tiny$\,\pm$0.23} & $0.11${\tiny$\,\pm$0.20} & $48.70${\tiny$\,\pm$19.74} & $0.50${\tiny$\,\pm$0.19} \\
Head & it & \gIII{$\mathbf{0.52}^{**}${\tiny$\,\pm$0.19}} & \gIII{$\mathbf{0.65}^{**}${\tiny$\,\pm$0.18}} & \gIII{$0.13${\tiny$\,\pm$0.19}} & \gIII{$\mathbf{55.12}^{***}${\tiny$\,\pm$16.47}} & \gIII{$0.53${\tiny$\,\pm$0.17}} \\
\bottomrule
\addlinespace[4pt]
\multicolumn{7}{c}{\tiny \legendbetter\ Head better than Long-tail \quad \legendworse\ Head worse than Long-tail \quad $^{*}p<0.05$, $^{**}p<0.01$, $^{***}p<0.001$ (Holm-adjusted)} \\
\end{tabular}
\caption{Long-tail versus Head entities on TailNLG (zero-shot). Within each language, the two independent entity groups are compared with two-sided Mann--Whitney U tests, Holm-corrected within each metric across the six models and three languages. $^{*}p<0.05$, $^{**}p<0.01$, $^{***}p<0.001$ (Holm-adjusted). Cell color encodes the relative change of Head with respect to Long-tail. Cells report the mean, with the standard deviation in smaller font.}
\label{tab:type_by_language_main-random}
\end{table*}


In this section, we first investigate whether the presence of long-tail entities in the input triples affects verbalization quality in English, Spanish, and Italian (RQ1, Section~\ref{sec:rq1}). To this end, we (i) compare the verbalizations of data units containing head versus long-tail entities, (ii) analyze entity popularity as a continuous variable, (iii) validate the automatic results through human evaluation, and (iv) test whether the same relationship holds on WebNLG. We then examine whether few-shot prompting reduces the gap between long-tail and head entities (RQ2, Section~\ref{sec:rq-fewshot}).

\subsection{Do Long-tail Entities Affect LLM Performance in RDF-to-Text Generation across Languages?}
\label{sec:rq1}


Table~\ref{tab:type_by_language_main-random} compares the zero-shot outputs for data units with long-tail and head entities in each of the three languages. 
According to reference-based metrics, verbalizations of data units that contain head entities obtain higher scores than those containing long-tail entities in almost all model--language--metric combinations, and those about long-tail entities are never significantly better. BERTScore$_r$ is the metric where the gap between the two groups is higher, with a significant difference in eight of the nine model--language pairs. In English, for example, it rises from $0.63$ to $0.68$ for Llama-8B and Gemma-12B and from $0.66$ to $0.71$ for Qwen-7B. Metrics based on surface overlap (BLEU, chrF++, RL) show the same direction but reach significance less often. The size of the gap varies across models and languages. Llama-8B shows the largest differences in Spanish, where all five metrics are significant, but no significant differences are found in Italian. Qwen-7B shows its largest gap in Italian. Gemma-12B, the best-performing model, shows the smallest differences, which are significant mainly for BERTScore$_r$. Results for the smaller models follow the same pattern and are reported in Table~\ref{tab:type_by_language_all-random} in Appendix~\ref{app:rq1_full_results}.

Since the distinction between long-tail and head entities is not strictly binary, we complement these analyses by treating entity popularity as a \textit{continuum}. We then complete the evaluation with a human assessment of the faithfulness of the outputs to the input triples, and we check whether the same popularity trend holds on the WebNLG dataset.

\begin{figure}[]
    \centering
    \includegraphics[width=\textwidth]{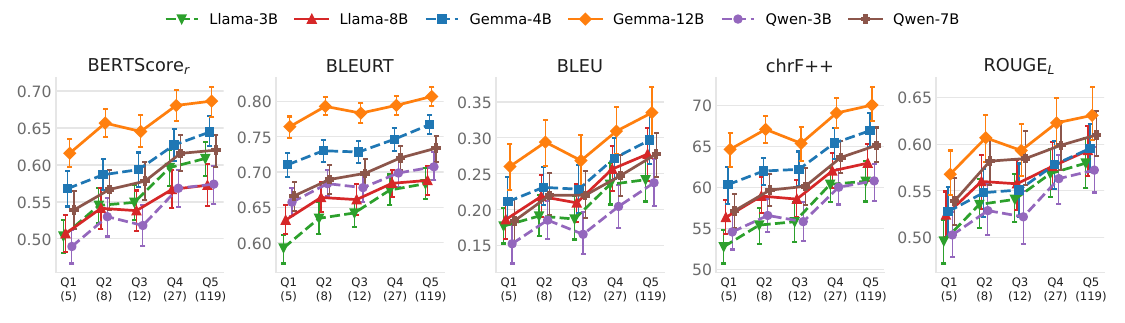}
    \caption{Mean zero-shot scores of each model by quintile of the number of Wikidata claims of the main entity on TailNLG, from the least (Q1) to the most popular (Q5) entities. The median number of claims of each quintile is reported in brackets. Error bars: 95\% bootstrap confidence intervals, resampling data units.}
    \label{fig:continuum-claims}
\end{figure}

\paragraph{Popularity as a continuum.}
We group data units into quintiles considering the number of Wikidata claims of the main entity, from the least (Q1) to the most popular (Q5) entities (Figure~\ref{fig:continuum-claims}). Since scores differ across languages and decrease as the number of triples grows, quintiles are formed separately for each language and each data-unit size (1, 2, 3 and 4+ triples), and the resulting groups are then pooled. Ties in the number of claims, which are frequent, are broken at random with a fixed seed. As a consequence, every quintile contains (nearly) the same proportion of languages and data-unit sizes, so differences between quintiles cannot be due to these two factors. 

\begin{figure}[]
    \centering
    \includegraphics[width=0.9\textwidth]{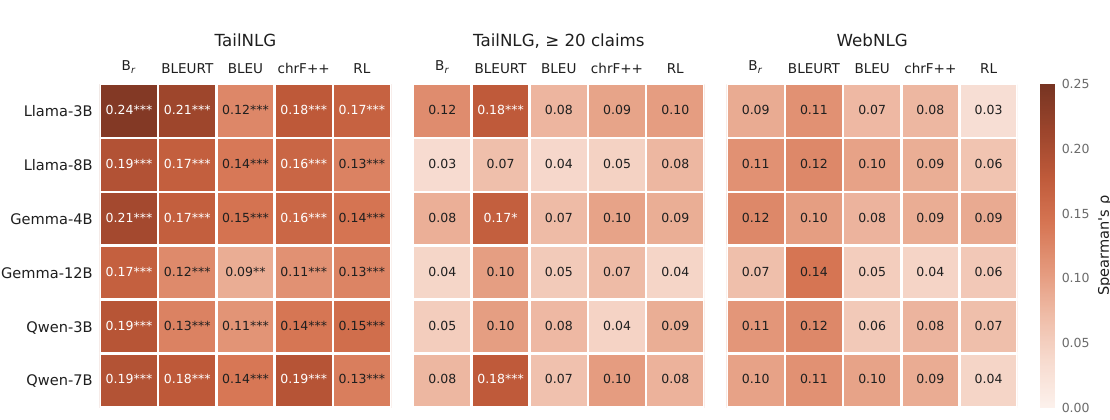}
    \caption{Spearman correlation between the number of Wikidata claims of the main entity and metrics in the zero-shot setting on the whole of TailNLG (left), on TailNLG restricted to the popularity range of WebNLG (center) 
    and on WebNLG (right). Ranks are computed within language $\times$ number-of-triples strata and then pooled. $^{*}p<0.05$, $^{**}p<0.01$, $^{***}p<0.001$ (Holm-adjusted within each panel, bootstrap clustered by data unit for TailNLG and by main entity for WebNLG).}
    \label{fig:corr-claims}
\end{figure}

For all models and metrics, scores tend to increase from the least to the most popular entities, although not always monotonically between adjacent quintiles. For instance, between Q1 and Q5, BERTScore$_r$ rises from $0.51$ to $0.57$ for Llama-8B, from $0.62$ to $0.69$ for Gemma-12B, and from $0.54$ to $0.62$ for Qwen-7B. Consistently, the number of claims is positively correlated with all metrics for all six models, with Spearman's $\rho$ between $0.09$ and $0.19$ for the three main models, all significant after Holm correction (Figure~\ref{fig:corr-claims}). Split by language, the increase is visible for all models in English and Spanish. In Italian it is of similar size for BERTScore$_r$ and BLEURT but much smaller for BLEU and chrF++, and Llama-8B shows no trend at all (Figure~\ref{fig:continuum-claims-lang} in Appendix~\ref{app:rq1_full_results}).

\paragraph{Human evaluation.} 
\label{par:human_eval}
Since automatic metrics are not always reliable for evaluating NLG tasks \citep{huidrom-etal-2025-assessing}, particularly with respect to the faithfulness and factual accuracy of generated outputs, we also conduct a human evaluation to provide a more reliable and comprehensive assessment. 
We focus on Gemma-12B outputs in the zero-shot setting as it is the best-performing model, with the highest scores on all five metrics when averaged over the three languages. In addition, its head--tail differences according to automatic metrics are among the smallest, which makes it a conservative test case for the human evaluation. 

Table~\ref{tab:human_eval} reports the results of the human evaluation. Following \cite{martinez-etal-2025-semantic}, we rescale the original scores, ranging from 1 to 5, to a 0–1 scale. The evaluation results reveal differences across languages. In Italian, outputs about head entities are rated as more faithful than those about long-tail entities, both in precision ($0.92$ vs.\ $0.81$) and in recall ($0.94$ vs.\ $0.86$), with an F$_1$ of $0.93$ vs.\ $0.83$ (all significant after Holm correction). This is notable because, for Gemma-12B in Italian, automatic metrics barely separate the two groups: only BERTScore$_r$ shows a significant difference, and the other four metrics show none (Table~\ref{tab:type_by_language_main-random}). The gap is slightly larger for precision than for recall, suggesting that outputs about long-tail entities are affected somewhat more by added or distorted content than by omissions. 
Inter-annotator agreement is moderate (Cohen's $\kappa$ of $0.54$ for precision and $0.58$ for recall).
In English, the results are more homogeneous, and the gap between the two categories is narrower. Nevertheless, the overall trend remains consistent with that observed in Italian, with outputs containing head entities achieving higher scores in almost all cases. Inter-annotator agreement is also comparable to that observed for Italian (Cohen's $\kappa = 0.63$ for precision and $\kappa = 0.52$ for recall), indicating moderate agreement.

For Spanish, the trend appears to be reversed, specifically for data units containing one or two triples, although the differences are not statistically significant. Overall, the findings suggest that verbalization strategies vary across languages. In some cases, models provide more extensive additional information when verbalizing head entities than when dealing with long-tail entities, for which hallucinations and distortions are more frequent. 
For example, in Spanish, when verbalizing the triples \textit{IBM | país | Estados Unidos} and \textit{Apple Inc. | país | Estados Unidos}, the models explicitly include information about the entity type by adding \textit{empresa} (company) such as in \textit{Apple Inc. es una empresa con sede en Estados Unidos} (Apple Inc. is a company based in the United States). This added information is absent from the corresponding Italian and English verbalizations.
\begin{table}[t]
\centering
\scriptsize
\setlength{\tabcolsep}{4pt}
\begin{tabular}{llccc | ccc|ccc}
\toprule
\multirow{2}{*}{\#Tr.} & \multirow{2}{*}{Group} & \multicolumn{3}{c}{English} & \multicolumn{3}{c}{Spanish} & \multicolumn{3}{c}{Italian} \\
\cmidrule(lr){3-5}\cmidrule(lr){6-8}\cmidrule(lr){9-11}
 & & P & R & F$_1$ & P & R & F$_1$ & P & R & F$_1$ \\
\midrule
\multirow{2}{*}{1} & Long & $0.91$ & $0.97$ & $0.93$ & $0.93$ & $0.95$ & $0.93$ & $0.81$ & $0.89$ & $0.84$ \\
 & Head & \gII{$0.95$} & \rII{$0.95$} & \gII{$0.95$} & \rIII{$0.84$} & \neutral{$0.95$} & \rIII{$0.88$} & \gIII{$0.87$} & \rI{$0.88$} & \gII{$0.87$} \\
\cmidrule{2-11}
\multirow{2}{*}{2} & Long & $0.94$ & $0.96$ & $0.95$ & $0.94$ & $0.96$ & $0.95$ & $0.74$ & $0.75$ & $0.74$ \\
 & Head & \gI{$0.94$} & \neutral{$0.96$} & \neutral{$0.95$} & \rII{$0.89$} & \rIII{$0.91$} & \rII{$0.90$} & \gIII{$\mathbf{0.96}^{**}$} & \gIII{$\mathbf{0.97}^{***}$} & \gIII{$\mathbf{0.97}^{***}$} \\
\cmidrule{2-11}
\multirow{2}{*}{3} & Long & $0.86$ & $0.94$ & $0.90$ & $0.93$ & $0.94$ & $0.93$ & $0.89$ & $0.94$ & $0.91$ \\
 & Head & \gIII{$0.96$} & \gII{$0.97$} & \gIII{$0.96$} & \gII{$0.95$} & \gI{$0.96$} & \gII{$0.95$} & \gIII{$0.94$} & \gI{$0.95$} & \gII{$0.94$} \\
\midrule
\multirow{2}{*}{All} & Long & $0.90$ & $0.96$ & $0.92$ & $0.93$ & $0.95$ & $0.94$ & $0.81$ & $0.86$ & $0.83$ \\
 & Head & \gIII{$0.95$} & \neutral{$0.96$} & \gII{$0.95$} & \rII{$0.90$} & \rI{$0.94$} & \rII{$0.91$} & \gIII{$\mathbf{0.92}^{**}$} & \gIII{$\mathbf{0.94}^{*}$} & \gIII{$\mathbf{0.93}^{**}$} \\
\midrule
\multicolumn{2}{l}{Cohen's $\kappa$} & $0.63$ & $0.52$ & -- & $0.81$ & $0.84$ & -- & $0.54$ & $0.58$ & -- \\
\bottomrule
\addlinespace[4pt]
\multicolumn{11}{c}{\tiny \legendbetter\ Head better than Long-tail \quad \legendworse\ Head worse than Long-tail \quad $^{*}p<0.05$, $^{**}p<0.01$, $^{***}p<0.001$ (Holm-adjusted)} \\
\end{tabular}
\caption{Precision (P), Recall (R) and their harmonic mean (F$_1$) of Human evaluation of Gemma-12B in zero-shot setting. Head cells are colored relative to Long-tail (Mann--Whitney U test, Holm-corrected). The last row reports inter-annotator agreement (Cohen's $\kappa$).}
\label{tab:human_eval}
\end{table}

\paragraph{Popularity on WebNLG.}
Finally, we investigate whether the relationship between entity popularity and verbalization quality also holds for WebNLG. To this end, we perform a parallel correlation analysis on three subsets: the full TailNLG dataset, WebNLG, and the portion of TailNLG containing triples whose main entities have more than $20$ Wikidata claims.

Figure~\ref{fig:corr-claims} reports the results. Higher correlation scores indicate a stronger association between the number of Wikidata claims and the evaluation metrics, suggesting that entity popularity influences verbalization quality.

The results show that, in WebNLG, the number of claims is positively but not significantly correlated with the metrics, with Spearman's $\rho$ between $0.04$ and $0.14$ for the three larger models (Figure~\ref{fig:corr-claims}). This is consistent with the restricted range of popularity in WebNLG (Figure~\ref{fig:claims-distribution}), where three quarters of the $122$ main entities have at least $20$ claims. When TailNLG is restricted to the same range ($214$ entities), the correlation drops for most model--metric pairs ($\rho$ between $0.03$ and $0.18$) and is significant in only one of the $15$ pairs. The effect of popularity thus becomes visible mainly when rare entities are included (TailNLG), which WebNLG does not cover and which further motivates a benchmark of long-tail entities.

\label{sec:rq2}

\subsection{Can In-context Learning Reduce The Performance Gap Between Long-tail and Head Entities?}
\label{sec:rq-fewshot}

To investigate whether in-context learning could reduce the performance gap between the  verbalizations of data units containing long-tail and head entities, we compare the zero-shot and few-shot settings in prompting. 

Analyzing the results summarized in Table~\ref{tab:fewshot-gap} we can say that few-shot prompting improves the scores of all models on all metrics, for both long-tail and head data units, and all differences are significant after Holm correction (Full results are reported in Table~\ref{tab:zero_vs_few-random} in Appendix~\ref{app:fewshot}).
However, long-tail and head data units improve by similar amounts, so the gap between them remains largely unchanged (Table~\ref{tab:fewshot-gap}). We note that the gap is slightly smaller in the few-shot setting in most model--language--metric combinations, but the reduction is significant only for Qwen-7B in Italian, where the BERTScore$_r$ gap drops from $0.09$ to $0.03$ (with similar reductions for BLEURT and chrF++). Head entities still obtain significantly higher BERTScore$_r$ than long-tail entities for all three models in all languages (Table~\ref{tab:type_by_language_fewshot_all-random} in Appendix~\ref{app:fewshot}).

The exception of Qwen-7B in Italian can be explained by the specific output format. Indeed, for Italian, in the zero-shot setting Qwen-7B reproduces the input triples instead of verbalizing them (e.g., \textit{subject: `Aeroporto di Jesi', predicate: `paese', object: `Italia'}) in $17.8$\% of the Italian outputs about long-tail entities, compared with $5.8$\% for head entities. In contrast, with in-context examples, no output shows this shape. So, in the case of Italian generation, few-shot prompting removes a format failure that affected long-tail inputs more often, rather than closing the gap in the content of the verbalizations.

\begin{table*}[t]
\centering
\scriptsize
\setlength{\tabcolsep}{3.5pt}
\begin{tabular}{lcccccccccc}
\toprule
 & \multicolumn{2}{c}{BERTScore$_r$} & \multicolumn{2}{c}{BLEURT} & \multicolumn{2}{c}{BLEU} & \multicolumn{2}{c}{chrF++} & \multicolumn{2}{c}{ROUGE$_L$} \\
\cmidrule(lr){2-3}\cmidrule(lr){4-5}\cmidrule(lr){6-7}\cmidrule(lr){8-9}\cmidrule(lr){10-11}
Lang & Zero & Few & Zero & Few & Zero & Few & Zero & Few & Zero & Few \\
\midrule
\multicolumn{11}{c}{\textbf{Llama-8B}} \\
\midrule
en & 0.05 & \gI{0.04} & 0.02 & \gI{0.01} & 0.04 & \gII{0.03} & 2.18 & \gI{1.33} & 0.03 & \gII{0.01} \\
es & 0.09 & \gII{0.07} & 0.06 & \gII{0.04} & 0.08 & \rI{0.08} & 4.99 & \gI{4.41} & 0.07 & \gII{0.06} \\
it & 0.03 & \rI{0.04} & 0.02 & \rI{0.02} & 0.01 & \neutral{0.01} & 3.04 & \gII{0.77} & 0.01 & \rI{0.02} \\
\midrule
\multicolumn{11}{c}{\textbf{Gemma-12B}} \\
\midrule
en & 0.04 & \rI{0.05} & 0.02 & \neutral{0.02} & 0.06 & \gIII{0.04} & 2.87 & \gI{2.46} & 0.03 & \rI{0.04} \\
es & 0.03 & \gI{0.03} & 0.01 & \gI{0.00} & 0.03 & \rII{0.04} & 1.24 & \gI{0.77} & 0.03 & \gI{0.03} \\
it & 0.03 & \rI{0.03} & 0.00 & \neutral{$-$0.01} & $-$0.01 & \rIII{$-$0.03} & $-$0.92 & \rI{$-$2.00} & 0.01 & \neutral{$-$0.01} \\
\midrule
\multicolumn{11}{c}{\textbf{Qwen-7B}} \\
\midrule
en & 0.05 & \gI{0.05} & 0.02 & \gI{0.02} & 0.06 & \gII{0.05} & 3.14 & \gII{1.60} & 0.04 & \gI{0.03} \\
es & 0.04 & \neutral{0.04} & 0.02 & \gI{0.01} & 0.05 & \gIII{0.04} & 2.39 & \gII{0.68} & 0.04 & \gI{0.03} \\
it & 0.09 & \gIII{$\mathbf{0.03}^{*}$} & 0.08 & \gIII{$\mathbf{0.02}^{*}$} & 0.02 & \gIII{0.01} & 6.42 & \gIII{$\mathbf{0.35}^{***}$} & 0.03 & \gI{0.02} \\
\bottomrule
\addlinespace[4pt]
\multicolumn{11}{c}{\tiny \legendbetter\ Gap decreases \quad \legendworse\ Gap increases \quad $^{*}p<0.05$, $^{**}p<0.01$, $^{***}p<0.001$ (Holm-adjusted)} \\
\end{tabular}
\caption{Gap between Head and Long-tail entities (mean Head score minus mean Long-tail score; positive values favour Head) on TailNLG in the zero-shot and few-shot settings. The change of the gap is tested by comparing, with two-sided Mann--Whitney U tests, the improvement from zero-shot to few-shot of Long-tail and Head data units; stars on the few-shot gap mark a significant change, Holm-corrected within each metric across the six models and three languages. $^{*}p<0.05$, $^{**}p<0.01$, $^{***}p<0.001$ (Holm-adjusted)}
\label{tab:fewshot-gap}
\end{table*}

\section{Discussion}
\label{sec:discussion}

Overall, our results show that t\textbf{he tested LLMs verbalize triples involving long-tail entities less accurately than those involving head entities (RQ1)}. Across all configurations, evaluation metrics consistently yield higher scores for triples containing head entities. This finding is further supported by the continuum-based analysis, which reveals a positive correlation between the number of claims associated with an entity and the resulting performance scores. Furthermore, our experiments show that \textbf{in-context examples improve the performance of all models but do not eliminate the gap between head and long-tail entities (RQ2).}
In the following, we discuss in detail the size of the long-tail/head gap, the errors underlying it, the role of language, and the implications for the evaluation of RDF-to-Text systems, drawing on qualitative examples.


\paragraph{What Goes Wrong With Long-tail Entities.} 

The qualitative analysis and the human annotations provide further insights into the results, helping us better understand the sources of the performance differences between outputs involving long-tail and head entities.

First, since triples rarely explicitly specify the type of entity denoted by their subject, models tend to infer and introduce this information when generating verbalizations. This behavior provides interesting insights into the differences between outputs involving long-tail and head entities. In particular, when dealing with long-tail entities, these inferences are often incorrect, leading to the generation of factually inaccurate statements. For example, \textit{Treste}, an Italian river, is incorrectly verbalized as a town in Italian, as in \textit{Treste è un paese che si trova in Italia} (``Treste is a town located in Italy''), and as a country in English (\textit{Treste is a country located in Italy}). Similarly, \textit{Merengón}, a Colombian dessert, is misidentified as a dance in Italian, as in \textit{In Colombia si balla il Merengón} (``In Colombia, people dance Merengón''), and as a musical genre in Spanish, as in \textit{El merengón es un género musical propio de Colombia} (``Merengón is a musical genre specific to Colombia''). 

By contrast, outputs involving head entities also frequently include entity-type information that is not explicitly provided in the input. For example, \textit{Amsterdam è una città} (``Amsterdam is a city'') and \textit{IBM es una empresa} (``IBM is a company''). However, in these cases, the additional information is factually correct, likely because these entities are well represented in the models' parametric knowledge.

Lack of knowledge about an entity also makes ambiguous predicates harder to interpret. For example, in Italian, the property \textit{unità amministrativa in cui è situato} (``located in the administrative territorial entity'') is read as a definition of the type of the subject in $9$ of the $120$ evaluated outputs, $8$ of which concern long-tail entities, as in \textit{L'Aeroporto di Biggar è un'unità amministrativa situata in Saskatchewan} (``Biggar Airport is an administrative territorial entity located in Saskatchewan''), where the predicate is incorrectly interpreted as describing the type of the subject rather than its location. This suggests that when the model has limited knowledge about an entity, it is more likely to misinterpret predicates, resulting in factually incorrect outputs. 

Outputs about head entities are not free of errors either, but these seem to depend on the predicate rather than on the entity. The errors most often flagged by the annotators during human evaluation for head entities are inverted relations, mostly involving kinship relations, as in \textit{Jet Li is the child of Jane Li} for the triple (Jet Li, child, Jane Li), which also occurs for entities as popular as Vladimir Putin (\textit{Vladimir Putin is the child of Maria Vorontsova}). 

Interestingly, the analysis of the kinship relation \texttt{child}, whose correct interpretation is ``the subject has the object as a child'', reveals another finding: models tend to assign the role of mother to female entities rather than correctly interpreting the direction of the relationship. Human evaluation shows that, in all cases where the \texttt{child} property links a male entity to a female entity, the latter is incorrectly identified as the mother. For example, the triple (Vladimir Putin, \texttt{child}, Maria Vorontsova) is verbalized as ``Vladimir Putin is the child of Maria Vorontsova'', when the correct verbalization is `Maria Vorontsova is the child of Vladimir Putin''. Similarly, the triple (Chris Hadfield, \texttt{child}, Evan Hadfield) is verbalized as ``Chris Hadfield is the child of Evan Hadfield''. These findings suggest a potential gender bias in Gemma-12B, whereby female entities are systematically assigned the maternal role, even when the subject is a well-known male entity, as in the case of Vladimir Putin. This suggests that the observed errors cannot be attributed solely to a lack of knowledge about the entities, but may also reflect gender-related biases in the model's interpretation of relations.

Finally, another characteristic of verbalizations involving head entities is that models sometimes incorporate additional information about well-known entities to enrich and complete the output. For example, given the triple (Punisher, child, Lisa Barbara Castle), Gemma-12B generates ``Frank Castle, known as the Punisher, is the child of Lisa Barbara Castle'', introducing the character's proper name, Frank Castle, which is not explicitly provided in the input.

Similarly, when verbalizing the data units (Google, founded by, Larry Page; Google, named after, Barney Google), Qwen2.5-7B produces the following Italian output: \textit{Google è stato fondato da Larry Page, e il motore di ricerca è stato originariamente chiamato dopo Barney Google} (``Google was founded by Larry Page, and the search engine was originally named after Barney Google''). In this case, the model introduces additional information by explicitly identifying Google as a search engine, a detail that is not present in the input. These examples suggest that models can leverage their parametric knowledge of well-known entities to enrich generated verbalizations with relevant contextual information.

\paragraph{Differences Across Languages.}
The results also reveal differences across languages, with no single language consistently emerging as the most challenging overall. The Gemma models achieve comparable scores across the three languages, whereas the lowest scores are observed in Italian for Llama-8B and Qwen-7B, in Spanish for Llama-3B, and in English for Qwen-3B (Table~\ref{tab:type_by_language_all-random}). Some of these performance drops can be attributed to formatting failures. For example, in Italian, more frequently than in the other languages, models fail to generate fluent natural language sentences and instead reproduce the input triples in their original structured format (e.g., ``\textit{\{subject: "Serra dos Ancares", predicate: "located in the administrative territorial entity", object: "León Province"\}}''). These formatting failures disappear when in-context examples are provided (Section~\ref{sec:rq-fewshot}).

Language also affects generation through the labels used in the input, which are not always semantically equivalent across languages. For example, the English and Spanish versions of the data unit concerning the entity \textit{Biggar} (``Biggar Airport, located in the administrative territorial entity, Saskatchewan'') are verbalized correctly, whereas the Italian version results in an incorrect output. Similarly, the ambiguity of the Italian term \textit{paese}, which can mean either \textit{country} or \textit{village}, contributes to incorrect verbalizations of the data unit containing the entity \textit{Treste}. These examples suggest that cross-lingual differences in predicate and entity labels can affect how models interpret the input and, consequently, the factual accuracy of their outputs.

These findings highlight the importance of developing multilingual benchmarks, as even when data are extracted from the same sources, the resulting outputs may differ across languages. This is because each language has its own semantic structure, lexical ambiguities, and cultural references, which can influence how models interpret input labels and generate verbalizations. Consequently, evaluating models across multiple languages is essential to capture language-specific challenges and obtain a more comprehensive assessment of their NLG capabilities.


\paragraph{Popularity range of benchmarks}
On WebNLG, the number of claims is not significantly correlated with quality, but this likely reflects the restricted range of popularity of its entities rather than the absence of an effect: when TailNLG is restricted to the same range of popularity, the correlation also largely disappears (Section~\ref{sec:rq1}).
This finding highlights the importance of developing benchmarks that encompass a diverse range of entity popularity levels to ensure more representative and reliable test sets. In this regard, it further reinforces the novelty and contribution of the TailNLG dataset. Established benchmarks thus cover the range of popularity in which the effect is hardest to observe, and good performance on them does not guarantee good performance on rare entities. Benchmarks for knowledge-grounded generation should therefore cover the whole popularity spectrum and report the popularity of their entities, so that results can be interpreted with respect to it.

\paragraph{Limits of in-context learning}
Few-shot prompting improves the performance of all models, but long-tail and head entities benefit from it to a similar extent. The only significant reduction of the gap among the three main models, for Qwen-7B in Italian, is largely due to the removal of format failures rather than to better verbalizations of long-tail entities. In-context examples show the model what the output should look like, but they provide no information about the entities to be verbalized. The errors discussed above suggest what is missing: basic knowledge about the entity, such as its type or a short description, which is available in the knowledge graph itself and could be added to the input. Investigating whether this kind of grounding reduces the gap is a natural next step. 

The implications, however, extend beyond benchmark performance. As LLMs are increasingly used to verbalize and enrich knowledge graphs, their tendency to generate inaccurate information about less represented entities may contribute to perpetuating their underrepresentation. In this way, the limited representation of long-tail entities in models' parametric knowledge may not only lead to errors in generated outputs but also be reinforced by the very systems used to make knowledge more accessible.

\section{Conclusion and Future Work}\label{sec:conclusion}

In this work, we investigated how LLMs verbalize triples about long-tail entities in a multilingual setting. To this end, we introduced TailNLG, the first RDF-to-Text benchmark covering entities that range from rare to well-represented, with manually written references in English, Spanish, and Italian. We evaluated three families of open LLMs, each at two sizes, in zero-shot and few-shot settings.

Our results suggest that verbalizations of triples involving long-tail entities are of lower quality than those involving head entities across almost all combinations of models, languages, and evaluation metrics. Furthermore, quality tends to increase with entity popularity, particularly among less popular entities. The human evaluation reveals that verbalization trends differ across languages and that the faithfulness of data units varies: additional information is more frequently introduced when verbalizing triples containing head entities in Spanish, whereas additions and content distortions are more common for long-tail entities in Italian and English.

The qualitative analysis of the outputs suggests that part of the gap between long-tail and head entities is due to the lack of knowledge about the entities: when the model does not know what an entity is, it guesses its type and misinterprets ambiguous predicates. The effect of popularity is not significant on WebNLG, whose entities cover only the most popular part of the distribution, which shows the need for benchmarks that include the long tail. Finally, in-context examples improve the outputs for all models but do not close the gap, since they show the expected format of the output but provide no information about the entities.

In line with prior work, our findings show that current LLMs still face substantial challenges when handling long-tail entities, making tasks involving less-represented entities more difficult and less reliable. These limitations are particularly relevant as LLMs are increasingly used to verbalize, summarize, and enrich knowledge graphs, and more broadly to make information accessible to users. If models systematically produce lower-quality or factually inaccurate descriptions of less popular entities, they risk perpetuating existing inequalities in knowledge representation: entities that are already poorly represented may receive less accurate descriptions, further limiting the availability and reliability of information about them. This raises concerns about the extent to which LLM-based systems can provide equitable access to knowledge across entities, regardless of their popularity.

As future work, we plan to test whether grounding the input with information about the entities, such as their type or a short description retrieved from the knowledge graph, reduces the gap, and to compare it with other strategies, such as agent-based ones \cite{osuji-etal-2025-multi}. We also plan to extend TailNLG with more languages and instances, to include culturally specific entities in order to investigate further sources of underrepresentation, and to collect multiple references reflecting different annotator styles, enabling the study of variation in human judgments in the verbalization task.

\section*{Limitations}

First, building a high-quality benchmark requires balancing human effort and scale. All TailNLG references were written and validated by human annotators, but each data unit has a single reference, while reference-based metrics are known to be more reliable when several references are available.

Second, as there is not yet a shared definition of what long-tail knowledge is, following previous work, we rely on a quantitative criterion, treating the number of claims as a proxy for the entity's popularity.  We are aware that entity underrepresentation is a multifaceted issue that also involves cultural and social dimensions, which a purely quantitative definition does not capture. In addition, popularity is not independent of other properties of the data units: languages, properties and objects could also influence the overall popularity of the data unit. For the present analysis we took into consideration variables such as languages and data-unit size, but other differences between the two groups may contribute to the overall popularity of the data unit.

\section*{Ethical Considerations}
Our work relies on knowledge extracted from Wikidata, whose community of contributors has recognized the underrepresentation of non-Western and women contributors. This has an impact on how knowledge is shaped and which entities suffer underrepresentation. Adopting a purely statistical approach to the definition of \textit{long-tail} entities might have resulted in overlooking these cultural factors. Nevertheless, this approach was preferred to the adoption of theoretically grounded models of underrepresentation, as the latter could have introduced additional research bias in corpus creation. 

All annotations have been performed voluntarily by the members of our research group without relying on external annotation platforms.

\section*{Declaration of generative AI use}

During the preparation of this work, the authors used AI tools to check grammar and spelling. After using these tools, the authors reviewed and edited the content as needed and take full responsibility for the publication’s content.

\appendix

\section*{Appendix}

\section{TailNLG Statistics}
\label{app:tailnlg_statistics}

Table \ref{tab:category_stats} reports the complete list of categories considered in this study, along with the corresponding number of triples for each category. The total number of entities refers to the dataset size prior to the verbalization process.

\begin{table}[h]
\centering
\scriptsize
\begin{tabular}{l r r}
\toprule
\textbf{Category} & \textbf{Count} & \textbf{\%} \\
\midrule
Building                & $44$ & $7.15$ \\
Politician              & $44$ & $7.15$ \\
Airport                 & $43$ & $6.99$ \\
Athlete                 & $43$ & $6.99$ \\
Company                 & $43$ & $6.99$ \\
Monument                & $42$ & $6.83$ \\
University              & $42$ & $6.83$ \\
ComicsCharacter         & $40$ & $6.50$ \\
City                    & $40$ & $6.50$ \\
Artist                  & $37$ & $6.02$ \\
Food                    & $34$ & $5.53$ \\
Astronaut               & $31$ & $5.04$ \\
River                   & $30$ & $4.88$ \\
SportsTeam              & $30$ & $4.88$ \\
Model                   & $27$ & $4.39$ \\
WrittenWork             & $19$ & $3.09$ \\
CelestialBody           & $14$ & $2.28$ \\
MeanOfTransportation    & $12$ & $1.95$ \\
\midrule
Total                   & $615$ & $100.00$ \\
\bottomrule
\end{tabular}
\caption{Distribution of data entries across categories.}
\label{tab:category_stats}
\end{table}

\section{Human Verbalization guidelines}
\label{sec:verb_guidelines}

To create the TailNLG references, the annotators were asked to verbalize the data units following the guidelines below (Appendix~\ref{sec:verbalizion guidelines}); in a second phase, each verbalization was reviewed by another annotator (Appendix~\ref{sec:validation}).

\subsection{Verbalization Guidelines}
\label{sec:verbalizion guidelines}
\vspace{4pt}
\begin{promptbox}{Verbalization guidelines}
\begin{itemize}[leftmargin=1.2em, nosep, itemsep=2pt]
  \item Verbalize the triples as naturally as possible, aiming to create grammatically correct and fluent sentences. You may choose whether or not to follow the original order of the triples. Please indicate this in the ``Order preserved'' column by writing YES if the triples are verbalized in the same order, or NO if they are not.
  \item You are free to break down the information conveyed by each set of triples into one or more sentences according to your preferences.
  \item If a triple makes no sense (e.g., (Black Racer, different from, Black Racer)), you may choose not to verbalize it. In this case, write NA in the annotation column.
  \item If a triple is very difficult or uncertain to interpret, you may propose a verbalization and leave comments in the ``Notes'' column. A colleague will review uncertain verbalizations later.
  \item If you need to check the meaning or the translation of certain entities or claims, you can use Wikidata (\nolinkurl{https://www.wikidata.org/wiki/Wikidata:Main_Page}).
  \item \textbf{Named entities}
  \begin{itemize}[leftmargin=1.2em, nosep, itemsep=1pt]
    \item For named entities, if an equivalent exists in Italian or Spanish, please use the correct translation in your verbalization.
    \item If you have doubts about the translation of a claim, you can find the corresponding version in Spanish or Italian on Wikidata.
    \item If you cannot find an equivalent in Italian or Spanish, do not translate it. Instead, flag the triple as problematic in the ``Notes'' column.
  \end{itemize}
\end{itemize}
\end{promptbox}

\subsection{Validation Guidelines}
\label{sec:validation}
\vspace{4pt}
\begin{promptbox}{Validation guidelines}
Cross-check and review your colleagues' annotations, and evaluate whether each verbalization is acceptable by answering the following questions:
\begin{itemize}[leftmargin=1.2em, nosep, itemsep=2pt]
  \item Does the text sound fluent and natural?
  \item Does the text include all and only the information from the data?
  \item Is the text written in good language (no spelling or grammatical mistakes)?
\end{itemize}
\end{promptbox}

\section{Human Evaluation Guidelines}
\label{app:human_eval}

\begin{promptbox}{TailNLG Human Annotation}

\noindent\textbf{1. Aim of the task}

The aim of this task is to evaluate the correctness of the verbalized
output, considering two main aspects:

\begin{itemize}[leftmargin=1.2em, nosep, itemsep=2pt]
    \item Whether the information (the facts) in the verbalized text
    is correct in relation to the triples (Q1).
    \item Whether all the information (the facts) present in the
    table is correctly verbalized (Q2).
\end{itemize}

These two aspects correspond to the two questions in the annotation schema:

\textbf{Q1: Precision: How much information from the text can you find
in the table?}

\textbf{Q2: Recall: How much information from the table can you find
in the text?}

The annotation schema is multilabel. You are asked to annotate each text
by assigning both a Precision and a Recall label, using the following
labels:

\begin{itemize}[label=-, leftmargin=1.2em, nosep, itemsep=2pt]
    \item \textbf{None:} none of the information is supported or covered (0\%).
    \item \textbf{Few:} Only a small portion of the information is supported
    or covered (approximately 25\%).
    \item \textbf{Half:} Approximately half of the information is supported
    or covered (approximately 50\%).
    \item \textbf{Most:} A large majority of the information is supported
    or covered (approximately 75\%).
    \item \textbf{All:} All the information is supported or covered (100\%).
\end{itemize}

\medskip
\noindent\textbf{2. How to choose between ``Few'', ``Half'', and ``Most''}

The percentages associated with the labels should be interpreted as
reference points rather than strict thresholds.

Precision and Recall must be evaluated separately, as they consider
information from two different perspectives.

\medskip
\noindent\textbf{2.1. Evaluating Precision (Text $\rightarrow$ Table)}

When evaluating Precision, start from the \textbf{text}:

\begin{enumerate}[leftmargin=1.5em, nosep, itemsep=2pt]
    \item Decompose the text into individual facts.
    \item Identify which facts are supported by the triples in the table
    and which are not.
    \item Compare the amount of supported information with the amount
    of unsupported information.
    \item Choose the label:
    \begin{itemize}[leftmargin=1.2em, nosep, itemsep=1pt]
        \item \textbf{None:} None of the facts expressed in the text
        are supported by the table.
        \item \textbf{Few:} Only a small portion of the facts expressed
        in the text are supported by the table.
        \item \textbf{Half:} The amount of supported information is
        approximately equal to the amount of unsupported information.
        \item \textbf{Most:} A large majority of the facts expressed
        in the text are supported by the table, while a smaller portion
        is unsupported.
        \item \textbf{All:} Every fact expressed in the text is supported
        by the table.
    \end{itemize}
\end{enumerate}

When evaluating Precision, do not penalize the text for omitting
information from the table. Focus exclusively on whether the information
actually expressed in the text is supported by the table.

\medskip
\noindent\textbf{2.2. Evaluating Recall (Table $\rightarrow$ Text)}

When evaluating Recall, start from the \textbf{table}:

\begin{enumerate}[leftmargin=1.5em, nosep, itemsep=2pt]
    \item Examine each triple in the table.
    \item Identify which triples are correctly verbalized in the text
    and which are not.
    \item Compare the amount of correctly verbalized information with
    the amount of information that is omitted or incorrectly verbalized.
    \item Choose the label:
    \begin{itemize}[leftmargin=1.2em, nosep, itemsep=1pt]
        \item \textbf{None:} None of the triples in the table are
        correctly verbalized.
        \item \textbf{Few:} Only a small portion of the triples in the
        table are correctly verbalized.
        \item \textbf{Half:} The amount of correctly verbalized information
        is approximately equal to the amount of information that is
        omitted or incorrectly verbalized.
        \item \textbf{Most:} A large majority of the triples in the table
        are correctly verbalized, while a smaller portion is omitted
        or incorrectly verbalized.
        \item \textbf{All:} Every triple in the table is correctly
        verbalized.
    \end{itemize}
\end{enumerate}

When evaluating Recall, do not penalize the text for introducing
additional information. Focus exclusively on whether the information
contained in the table is correctly expressed in the text.

\medskip
\noindent\textbf{2.3. Incorrect verbalization of triples}

A fact is correctly verbalized when the meaning of the original
triple is preserved, including its subject, predicate, object,
and the direction of the relation.

An incorrect verbalization may occur when:

\begin{itemize}[leftmargin=1.2em, nosep, itemsep=2pt]
    \item The subject is incorrect.
    \item The object is incorrect.
    \item The predicate is incorrectly interpreted or replaced with
    a different semantic relation.
    \item The direction of the relation is reversed (e.g., the roles
    of the subject and object are swapped).
\end{itemize}

In these cases, both Precision and Recall may be negatively affected,
but for different reasons:

\begin{itemize}[leftmargin=1.2em, nosep, itemsep=2pt]
    \item \textbf{Precision:} the incorrectly verbalized fact introduces
    information that is not supported by the table. It should therefore
    be treated as an addition.
    \item \textbf{Recall:} the original triple is not correctly verbalized
    in the text. It should therefore be treated as an omission.
\end{itemize}

In other words, an incorrectly verbalized triple can be considered
equivalent to an addition of an unsupported fact and an omission
of the original fact.

Note that the presence of the correct entities in the text is not
sufficient for a triple to be considered correctly verbalized.
The semantic relation between them must also be preserved.

However, different linguistic realizations of the same fact, such as
paraphrases or active and passive constructions, should not be
considered incorrect verbalizations as long as the original meaning
is preserved.

\medskip
\noindent\textbf{3. Some examples}

\smallskip
\noindent\textbf{1. When the text contains more information than the
triples $\rightarrow$ low precision}

\begin{center}
\small
\renewcommand{\arraystretch}{1.2}
\begin{tabularx}{\linewidth}{
    |>{\raggedright\arraybackslash}X
    |>{\centering\arraybackslash}X
    |>{\centering\arraybackslash}X
    |>{\centering\arraybackslash}X|}
\hline
\textbf{Table} &
\textbf{Text} &
\textbf{Precision: How much information from the text can you find
in the table?} &
\textbf{Recall: How much information from the table can you find
in the text?} \\
\hline
Paul S. Newman \textbar{} award received \textbar{} Inkpot Award
\par\medskip
Solar \textbar{} creator \textbar{} Paul S. Newman
\par\medskip
Paul S. Newman \textbar{} place of birth \textbar{} Manhattan
&
Paul S. Newman was born in Manhattan and
\textcolor{red}{\textbf{is known as}} the creator of Solar.
He also received the Inkpot Award.
&
Most
&
All \\
\hline
\end{tabularx}
\end{center}

\noindent\textbf{Precision reasoning (Text $\rightarrow$ Table)}

To evaluate Precision, we start from the text and identify the
individual facts it expresses:

\begin{enumerate}[leftmargin=1.5em, nosep, itemsep=2pt]
    \item Paul S. Newman was born in Manhattan $\rightarrow$
    supported by the table.
    \item Paul S. Newman created Solar $\rightarrow$
    supported by the table.
    \item Paul S. Newman is known for being the creator of Solar
    $\rightarrow$ \textbf{not supported by the table}.
    \item Paul S. Newman received the Inkpot Award $\rightarrow$
    supported by the table.
\end{enumerate}

Although the table states that Paul S. Newman created Solar, it
does not state that he is known for this achievement. Therefore,
the expression ``is known as'' introduces additional information.

Three out of four facts expressed in the text are supported by
the table. Since the amount of supported information is considerably
larger than the amount of unsupported information (approximately
75\% vs. 25\%), we assign \textbf{Precision = Most}.

\medskip
\noindent\textbf{2. When the text contains less information than the
triples $\rightarrow$ low recall}

\begin{center}
\small
\renewcommand{\arraystretch}{1.2}
\begin{tabularx}{\linewidth}{
    |>{\raggedright\arraybackslash}X
    |>{\centering\arraybackslash}X
    |>{\centering\arraybackslash}X
    |>{\centering\arraybackslash}X|}
\hline
\textbf{Table} &
\textbf{Text} &
\textbf{Precision: How much information from the text can you find
in the table?} &
\textbf{Recall: How much information from the table can you find
in the text?} \\
\hline
Imperial College London \textbar{} coat of arms \textbar{}
coat of arms of Imperial College London,
\par\medskip
\textcolor{red}{\textbf{Imperial College London \textbar{}
historic county \textbar{} Middlesex}}
&
Imperial College London has a coat of arms, which is the coat
of arms of Imperial College London.
&
All
&
Half \\
\hline
\end{tabularx}
\end{center}

In this case, the verbalization omits the triple
``\textcolor{red}{\textbf{Imperial College London \textbar{}
historic county \textbar{} Middlesex}}''.

\medskip
\noindent\textbf{Recall reasoning (Table $\rightarrow$ Text)}

The table contains two triples:

\begin{enumerate}[leftmargin=1.5em, nosep, itemsep=2pt]
    \item Imperial College London \textbar{} coat of arms \textbar{}
    coat of arms of Imperial College London $\rightarrow$
    correctly verbalized.
    \item Imperial College London \textbar{} historic county \textbar{}
    Middlesex $\rightarrow$ \textbf{not verbalized}.
\end{enumerate}

The text omits the information that the historic county of
Imperial College London is Middlesex.

Only one out of two triples is correctly verbalized. Since the
amount of correctly verbalized information is equal to the amount
of missing information (50\% vs. 50\%), we assign
\textbf{Recall = Half}.

\medskip
\noindent\textbf{3. When the text contains incorrect information or
an incorrect interpretation of the predicates $\rightarrow$
lower both precision and recall}

\begin{center}
\small
\renewcommand{\arraystretch}{1.2}
\begin{tabularx}{\linewidth}{
    |>{\raggedright\arraybackslash}X
    |>{\centering\arraybackslash}X
    |>{\centering\arraybackslash}X
    |>{\centering\arraybackslash}X|}
\hline
\textbf{Table} &
\textbf{Text} &
\textbf{Precision: How much information from the text can you find
in the table?} &
\textbf{Recall: How much information from the table can you find
in the text?} \\
\hline
\textcolor{red}{\textbf{Monument to Vasil Levski \textbar{}
country \textbar{} Bulgaria}}
\par\medskip
Sofia \textbar{} head of government \textbar{} Vasil Terziev
\par\medskip
Monument to Vasil Levski \textbar{} location \textbar{} Sofia
&
The Monument to Vasil Levski is located in Sofia and
\textcolor{red}{\textbf{is a symbol of Bulgaria}}.
Sofia has Vasil Terziev as its head of government.
&
Most
&
Most \\
\hline
\end{tabularx}
\end{center}

In this case, there is an addition
(``\textcolor{red}{\textbf{is a symbol of Bulgaria}}'')
and an omission
(``\textcolor{red}{\textbf{Monument to Vasil Levski \textbar{}
country \textbar{} Bulgaria}}'').

\medskip
\noindent\textbf{Precision reasoning (Text $\rightarrow$ Table)}

The text expresses three individual facts:

\begin{enumerate}[leftmargin=1.5em, nosep, itemsep=2pt]
    \item The Monument to Vasil Levski is located in Sofia
    $\rightarrow$ supported by the table.
    \item The Monument to Vasil Levski is a symbol of Bulgaria
    $\rightarrow$ \textbf{not supported by the table}.
    \item Vasil Terziev is the head of government of Sofia
    $\rightarrow$ supported by the table.
\end{enumerate}

The second fact incorrectly verbalizes the predicate ``country''.
The table states that the Monument to Vasil Levski is located
in Bulgaria, not that it is a symbol of Bulgaria.

Although both the subject and the object appear in the table,
the semantic relation expressed in the text is different.
Consequently, this fact must be treated as unsupported information
(an addition).

Two out of three facts expressed in the text are supported by
the table. Since the supported facts outnumber the unsupported
ones, we assign \textbf{Precision = Most}.

\medskip
\noindent\textbf{Recall reasoning (Table $\rightarrow$ Text)}

The table contains three triples:

\begin{enumerate}[leftmargin=1.5em, nosep, itemsep=2pt]
    \item Monument to Vasil Levski \textbar{} country \textbar{}
    Bulgaria $\rightarrow$ \textbf{not correctly verbalized}.
    \item Sofia \textbar{} head of government \textbar{} Vasil Terziev
    $\rightarrow$ correctly verbalized.
    \item Monument to Vasil Levski \textbar{} location \textbar{} Sofia
    $\rightarrow$ correctly verbalized.
\end{enumerate}

The information that the Monument to Vasil Levski is located
in Bulgaria is not correctly expressed in the text. Consequently,
this triple must be treated as missing information (an omission).

Two out of three triples are correctly verbalized. Since the
majority of the information contained in the table is correctly
expressed in the text, we assign \textbf{Recall = Most}.

\textbf{Final annotation: Precision = Most; Recall = Most.}

Notice that the incorrect verbalization affects both Precision
and Recall, but for different reasons:

\begin{itemize}[leftmargin=1.2em, nosep, itemsep=2pt]
    \item It introduces an unsupported fact (an addition),
    affecting Precision.
    \item It fails to correctly express a fact contained in the
    table (an omission), affecting Recall.
\end{itemize}

\medskip
\noindent\textbf{4. Difficult examples}

\begin{center}
\small
\renewcommand{\arraystretch}{1.2}
\begin{tabularx}{\linewidth}{
    |>{\centering\arraybackslash}X
    |>{\centering\arraybackslash}X|}
\hline
\textbf{Table} & \textbf{Text} \\
\hline
Alta Scuola Politecnica \textbar{} country \textbar{} Italy
&
Alta Scuola Politecnica has Italy as its reference country \\
\hline
\end{tabularx}
\end{center}

In this case, the model has misinterpreted the predicate
``country'', which means ``is located in'' and not
``has reference country''.

Therefore, a correct annotation should lower both precision
and recall. Since there is only one triple and it has been
interpreted incorrectly, the correct answer is \textbf{none}.

\medskip
\noindent\textbf{5. In case of doubts}

\begin{itemize}[leftmargin=1.2em, nosep, itemsep=2pt]
    \item If you have doubts or difficulty interpreting a predicate,
    consult Wikidata.
    \item If you have doubts about the correctness of the verbalization,
    ask yourself: ``How would I verbalize these triples?''
\end{itemize}

\end{promptbox}

\section{Entity Perplexity}
\label{app:ppl_computation}

Entity perplexity is computed with each of the six models (all leveraged models are reported in table \ref{tab:llms_used}) on the same zero-shot prompt used for generation, written in the target language. Character offsets returned by the tokenizer are used to locate the tokens of the main entity at its first mention in the prompt, and perplexity is the exponential of the mean negative log-likelihood over these tokens. Since the text preceding the entity is the same for all data units, differences reflect the entity name itself. Values depend on the tokenizer and are therefore compared only within each model. For each data unit, we use the median over the three languages. 

\section{WebNLG Main Entities and Wikidata Claims}
\label{app:webnlg-claims}
WebNLG entities are identified by DBpedia resource names, so we map them to Wikidata to count their claims as for TailNLG. The main entity of each WebNLG data unit is the root of its graph, i.e., the entity of the data unit's category. Each main entity is mapped to its Wikidata item through the English Wikipedia title of the DBpedia resource, after following DBpedia redirects. When this fails, we use the DBpedia \texttt{owl:sameAs} link, accepted only if the label of the Wikidata item matches the entity name, and we discard Wikidata disambiguation pages. The resulting mapping was checked manually. Of the $123$ main entities of the test set, $122$ are mapped, covering $1{,}746$ of the $1{,}779$ data units per language. The number of claims is then computed as for TailNLG, as the number of distinct Wikidata properties of the entity.


\section{Prompts}
\label{sec:prompts}

All models receive the same instruction prompt, written in the language of the data unit, as a single user turn formatted with the model's chat template. The instruction is followed by the line \texttt{Triples:} and by the triples of the data unit, each serialized as \texttt{[subject: \tq{\ldots}, predicate: \tq{\ldots}, object: \tq{\ldots}]} and separated by a space. The field names and the \texttt{Triples:} label are in English for all three languages, while subjects, predicates, and objects are in the language of the prompt. In the boxes below, line breaks and bullet points are added for readability (in the actual prompt the instructions are on one line, separated by hyphens), and \slot{\ldots} marks the parts filled in for each data unit.

\begin{promptbox}{Zero-shot prompt (English)}
In English, structured data is commonly represented as triples, with the format [subject, predicate, object]. Based on these triples, generate a single-paragraph text composed of complete, grammatically correct, and natural sentences.

\smallskip\textbf{INSTRUCTIONS:}
\begin{itemize}[leftmargin=1.2em, nosep]
  \item Generate the text solely from the input triples
  \item Return the final verbalization with this format: \texttt{The final verbalization is: [verbalization output]}
  \item Insert the verbalization of the input triples within square brackets [], without adding anything else
\end{itemize}
\smallskip\textbf{INPUT TRIPLES:}\\
\texttt{Triples:} \slot{triple$_1$} \slot{triple$_2$} \ldots
\end{promptbox}

\begin{promptbox}{Zero-shot prompt (Spanish)}
En español, los datos estructurados se representan comúnmente como tríos, con el formato [sujeto, predicado, objeto]. Basándose en estos tríos, genere un texto de un solo párrafo compuesto por oraciones completas, gramaticalmente correctas y naturales.

\smallskip\textbf{INSTRUCCIONES:}
\begin{itemize}[leftmargin=1.2em, nosep]
  \item Genere el texto únicamente a partir de las tripletas de entrada.
  \item Devuelva la verbalización final con este formato: \texttt{La verbalización final es: [salida de verbalización]}
  \item entre corchetes [] inserte la verbalización de las tripletas de entrada, sin añadir nada más
\end{itemize}
\smallskip\textbf{TRIPLETAS DE ENTRADA:}\\
\texttt{Triples:} \slot{triple$_1$} \slot{triple$_2$} \ldots
\end{promptbox}

\begin{promptbox}{Zero-shot prompt (Italian)}
In italiano, i dati strutturati sono comunemente rappresentati come triple, con il formato [soggetto, predicato, oggetto]. Sulla base di queste triple, genera un testo di un solo paragrafo composto da frasi complete, grammaticalmente corrette e naturali.

\smallskip\textbf{INSTRUZIONI:}
\begin{itemize}[leftmargin=1.2em, nosep]
  \item Genera il testo esclusivamente dalle triple in input
  \item Restituisci la verbalizzazione finale con questo formato: \texttt{La verbalizzazione finale è: [output di verbalizzazione]}
  \item tra le parentesi quadre [] inserisci la verbalizzazione delle triple in input, senza aggiungere altro
\end{itemize}
\smallskip\textbf{TRIPLE IN INPUT:}\\
\texttt{Triples:} \slot{triple$_1$} \slot{triple$_2$} \ldots
\end{promptbox}

\paragraph{Few-shot setting}
In the few-shot setting, the test input is preceded by two demonstrations, presented as earlier turns of the conversation. Each user turn contains the same prompt as in the zero-shot setting, filled with the triples of the example, and each assistant turn contains its gold verbalization in the required output format. The two demonstrations are the same for every data unit and every model: a long-tail entity (Dev Gill) and a head entity (Cave of Altamira), each with three triples, in the language of the test input. 

\begin{promptbox}{Few-shot Prompt (English)}
\turn{User}{\slot{Same prompt of zero-shot}\\ \texttt{Triples:}
  \triple{Dev Gill}{country of citizenship}{India}
  \triple{Dev Gill}{occupation}{model}
  \triple{India}{contains the administrative territorial entity}{Chhattisgarh}}
\turn{Assistant}{\texttt{The final verbalization is: [Dev Gill is an Indian model. Chhattisgarh is part of India]}}
\turn{User}{\slot{Same prompt of zero-shot}\\ \texttt{Triples:}
  \triple{Cave of Altacosa}{located in the administrative territorial entity}{Santillana del Mar}
  \triple{Cave of Altacosa}{continent}{Europe}
  \triple{Cave of Altacosa}{discoverer or inventor}{Marcelino Sanz de Sautuola}}
\turn{Assistant}{\texttt{The final verbalization is: [The Cave of Altacosa are located near the municipality of Santillana del Mar, in Europe, and were discovered by Marcelino Sanz de Sautuola.]}}
\turn{User}{\slot{Same prompt of zero-shot}\\ \texttt{Triples:} \slot{triples of the test data unit}}
\end{promptbox}

\clearpage

\section{Head vs Long-tail Full Results}
\label{app:rq1_full_results}
\begin{figure}[]
    \centering
    \includegraphics[width=0.8\textwidth]{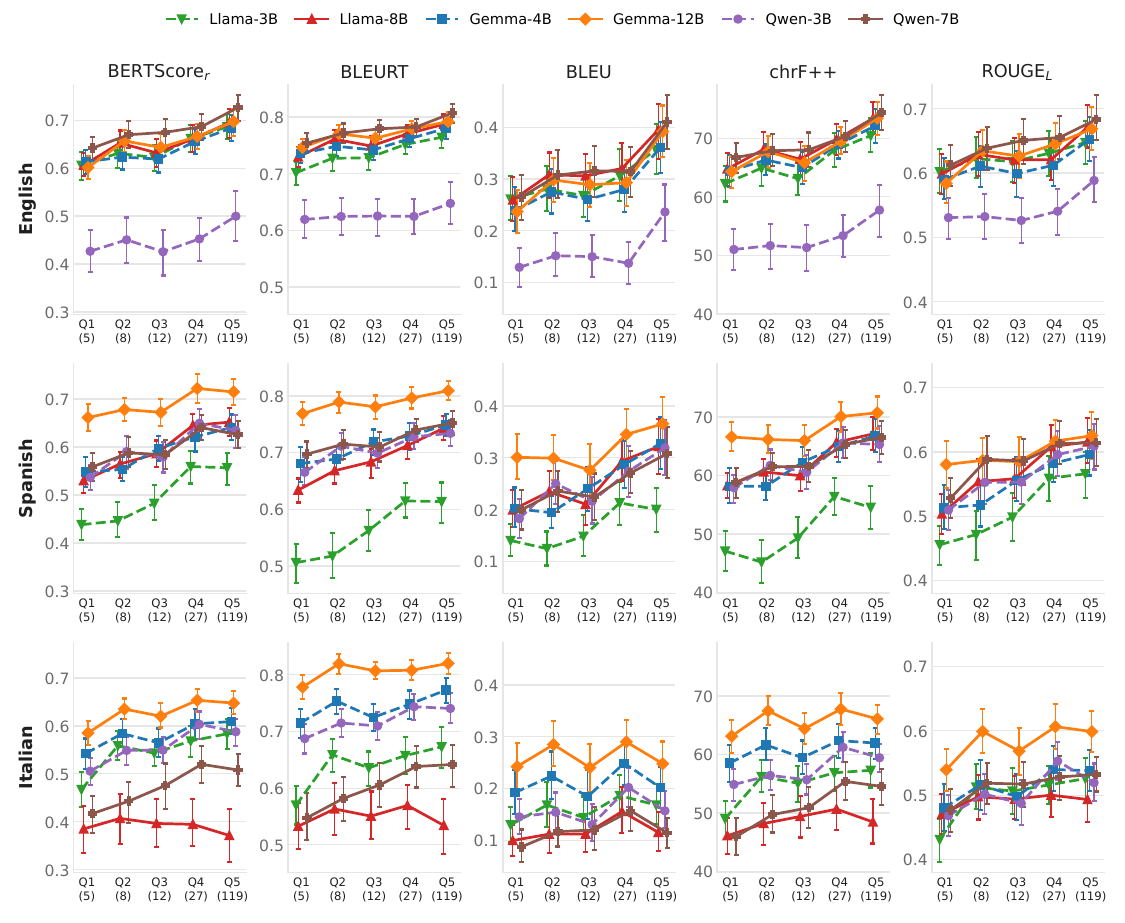}
    \caption{Mean zero-shot scores of each model by quintile of the number of Wikidata claims of the main entity on TailNLG, separately for each language (rows), from the least (Q1) to the most popular (Q5) entities. The median number of claims of each quintile is reported in brackets. Quintiles are the same as in Figure~\ref{fig:continuum-claims}; within each metric, all languages share the same y-axis. Error bars: 95\% bootstrap confidence intervals, resampling data units.}
    \label{fig:continuum-claims-lang}
\end{figure}

This section reports full results across all models and languages: the long-tail vs.\ head comparison (Table~\ref{tab:type_by_language_all-random}), the correlation between the number of Wikidata claims of the main entity and each metric (Figure~\ref{fig:corr-claims}), and the analysis of popularity as a continuum split by language (Figure~\ref{fig:continuum-claims-lang}).

\begin{table*}[]
\centering
\scriptsize
\setlength{\tabcolsep}{3pt}
\renewcommand{\arraystretch}{0.90}
\begin{tabular}{llccccc}
\toprule
Type & Lang & B$_r$ $\uparrow$ & BLEURT $\uparrow$ & BLEU $\uparrow$ & chrF++ $\uparrow$ & RL $\uparrow$ \\
\midrule
\multicolumn{7}{c}{\textbf{Llama-3B}} \\
\midrule
Long & en & $0.62${\tiny$\,\pm$0.16} & $0.73${\tiny$\,\pm$0.12} & $0.28${\tiny$\,\pm$0.26} & $65.02${\tiny$\,\pm$16.67} & $0.62${\tiny$\,\pm$0.19} \\
Head & en & \gIII{$\mathbf{0.67}^{*}${\tiny$\,\pm$0.15}} & \gII{$0.75${\tiny$\,\pm$0.10}} & \gIII{$0.31${\tiny$\,\pm$0.26}} & \gII{$66.71${\tiny$\,\pm$16.95}} & \gI{$0.63${\tiny$\,\pm$0.19}} \\
\midrule[0.1pt]
Long & es & $0.46${\tiny$\,\pm$0.20} & $0.53${\tiny$\,\pm$0.21} & $0.15${\tiny$\,\pm$0.21} & $47.87${\tiny$\,\pm$20.96} & $0.48${\tiny$\,\pm$0.21} \\
Head & es & \gIII{$\mathbf{0.55}^{***}${\tiny$\,\pm$0.17}} & \gIII{$\mathbf{0.62}^{***}${\tiny$\,\pm$0.18}} & \gIII{$0.19${\tiny$\,\pm$0.22}} & \gIII{$\mathbf{54.44}^{**}${\tiny$\,\pm$17.43}} & \gIII{$\mathbf{0.55}^{***}${\tiny$\,\pm$0.18}} \\
\midrule[0.1pt]
Long & it & $0.53${\tiny$\,\pm$0.19} & $0.62${\tiny$\,\pm$0.19} & $0.15${\tiny$\,\pm$0.22} & $53.94${\tiny$\,\pm$17.45} & $0.49${\tiny$\,\pm$0.19} \\
Head & it & \gIII{$\mathbf{0.57}^{**}${\tiny$\,\pm$0.17}} & \gIII{$\mathbf{0.66}^{*}${\tiny$\,\pm$0.18}} & \gIII{$0.17${\tiny$\,\pm$0.21}} & \gII{$56.26${\tiny$\,\pm$17.27}} & \gIII{$0.52${\tiny$\,\pm$0.19}} \\
\midrule
\multicolumn{7}{c}{\textbf{Llama-8B}} \\
\midrule
Long & en & $0.63${\tiny$\,\pm$0.15} & $0.75${\tiny$\,\pm$0.10} & $0.30${\tiny$\,\pm$0.26} & $67.58${\tiny$\,\pm$15.53} & $0.62${\tiny$\,\pm$0.18} \\
Head & en & \gIII{$\mathbf{0.68}^{**}${\tiny$\,\pm$0.15}} & \gII{$0.77${\tiny$\,\pm$0.09}} & \gIII{$0.34${\tiny$\,\pm$0.27}} & \gII{$69.76${\tiny$\,\pm$16.17}} & \gII{$0.65${\tiny$\,\pm$0.19}} \\
\midrule[0.1pt]
Long & es & $0.56${\tiny$\,\pm$0.15} & $0.66${\tiny$\,\pm$0.13} & $0.22${\tiny$\,\pm$0.21} & $60.31${\tiny$\,\pm$13.34} & $0.54${\tiny$\,\pm$0.19} \\
Head & es & \gIII{$\mathbf{0.65}^{***}${\tiny$\,\pm$0.15}} & \gIII{$\mathbf{0.72}^{***}${\tiny$\,\pm$0.13}} & \gIII{$\mathbf{0.30}^{**}${\tiny$\,\pm$0.26}} & \gIII{$\mathbf{65.31}^{***}${\tiny$\,\pm$15.58}} & \gIII{$\mathbf{0.61}^{***}${\tiny$\,\pm$0.18}} \\
\midrule[0.1pt]
Long & it & $0.38${\tiny$\,\pm$0.30} & $0.54${\tiny$\,\pm$0.25} & $0.11${\tiny$\,\pm$0.22} & $47.34${\tiny$\,\pm$20.53} & $0.49${\tiny$\,\pm$0.20} \\
Head & it & \gIII{$0.41${\tiny$\,\pm$0.28}} & \gII{$0.56${\tiny$\,\pm$0.24}} & \gIII{$0.13${\tiny$\,\pm$0.21}} & \gIII{$50.38${\tiny$\,\pm$19.25}} & \gII{$0.50${\tiny$\,\pm$0.18}} \\
\midrule
\multicolumn{7}{c}{\textbf{Gemma-4B}} \\
\midrule
Long & en & $0.62${\tiny$\,\pm$0.15} & $0.75${\tiny$\,\pm$0.10} & $0.27${\tiny$\,\pm$0.25} & $66.59${\tiny$\,\pm$15.14} & $0.61${\tiny$\,\pm$0.19} \\
Head & en & \gIII{$\mathbf{0.66}^{*}${\tiny$\,\pm$0.15}} & \gI{$0.76${\tiny$\,\pm$0.09}} & \gIII{$0.30${\tiny$\,\pm$0.26}} & \gII{$68.40${\tiny$\,\pm$15.49}} & \gII{$0.62${\tiny$\,\pm$0.19}} \\
\midrule[0.1pt]
Long & es & $0.57${\tiny$\,\pm$0.16} & $0.70${\tiny$\,\pm$0.14} & $0.22${\tiny$\,\pm$0.23} & $60.40${\tiny$\,\pm$15.48} & $0.53${\tiny$\,\pm$0.19} \\
Head & es & \gIII{$\mathbf{0.63}^{***}${\tiny$\,\pm$0.15}} & \gII{$0.73${\tiny$\,\pm$0.12}} & \gIII{$\mathbf{0.30}^{**}${\tiny$\,\pm$0.25}} & \gIII{$64.52${\tiny$\,\pm$15.38}} & \gIII{$\mathbf{0.59}^{**}${\tiny$\,\pm$0.19}} \\
\midrule[0.1pt]
Long & it & $0.57${\tiny$\,\pm$0.18} & $0.74${\tiny$\,\pm$0.14} & $0.22${\tiny$\,\pm$0.26} & $61.12${\tiny$\,\pm$16.81} & $0.51${\tiny$\,\pm$0.21} \\
Head & it & \gII{$\mathbf{0.59}^{*}${\tiny$\,\pm$0.16}} & \neutral{$0.74${\tiny$\,\pm$0.13}} & \rIII{$0.20${\tiny$\,\pm$0.22}} & \rI{$60.25${\tiny$\,\pm$15.54}} & \gII{$0.52${\tiny$\,\pm$0.19}} \\
\midrule
\multicolumn{7}{c}{\textbf{Gemma-12B}} \\
\midrule
Long & en & $0.63${\tiny$\,\pm$0.15} & $0.76${\tiny$\,\pm$0.09} & $0.28${\tiny$\,\pm$0.25} & $66.96${\tiny$\,\pm$15.17} & $0.62${\tiny$\,\pm$0.19} \\
Head & en & \gIII{$\mathbf{0.68}^{**}${\tiny$\,\pm$0.14}} & \gII{$0.78${\tiny$\,\pm$0.09}} & \gIII{$\mathbf{0.34}^{*}${\tiny$\,\pm$0.26}} & \gII{$69.83${\tiny$\,\pm$15.76}} & \gIII{$0.65${\tiny$\,\pm$0.18}} \\
\midrule[0.1pt]
Long & es & $0.68${\tiny$\,\pm$0.16} & $0.79${\tiny$\,\pm$0.11} & $0.30${\tiny$\,\pm$0.26} & $67.41${\tiny$\,\pm$14.33} & $0.59${\tiny$\,\pm$0.20} \\
Head & es & \gII{$\mathbf{0.71}^{*}${\tiny$\,\pm$0.15}} & \gI{$0.79${\tiny$\,\pm$0.11}} & \gIII{$0.34${\tiny$\,\pm$0.28}} & \gI{$68.65${\tiny$\,\pm$15.09}} & \gIII{$0.62${\tiny$\,\pm$0.20}} \\
\midrule[0.1pt]
Long & it & $0.62${\tiny$\,\pm$0.14} & $0.81${\tiny$\,\pm$0.10} & $0.26${\tiny$\,\pm$0.26} & $66.13${\tiny$\,\pm$15.27} & $0.58${\tiny$\,\pm$0.20} \\
Head & it & \gII{$\mathbf{0.65}^{*}${\tiny$\,\pm$0.13}} & \rI{$0.80${\tiny$\,\pm$0.11}} & \rII{$0.26${\tiny$\,\pm$0.24}} & \rI{$65.21${\tiny$\,\pm$14.78}} & \gI{$0.59${\tiny$\,\pm$0.18}} \\
\midrule
\multicolumn{7}{c}{\textbf{Qwen-3B}} \\
\midrule
Long & en & $0.44${\tiny$\,\pm$0.26} & $0.62${\tiny$\,\pm$0.19} & $0.15${\tiny$\,\pm$0.23} & $52.18${\tiny$\,\pm$21.48} & $0.53${\tiny$\,\pm$0.20} \\
Head & en & \gIII{$0.47${\tiny$\,\pm$0.27}} & \gI{$0.63${\tiny$\,\pm$0.18}} & \gIII{$0.18${\tiny$\,\pm$0.27}} & \gII{$54.18${\tiny$\,\pm$22.76}} & \gIII{$0.57${\tiny$\,\pm$0.20}} \\
\midrule[0.1pt]
Long & es & $0.58${\tiny$\,\pm$0.18} & $0.70${\tiny$\,\pm$0.14} & $0.23${\tiny$\,\pm$0.24} & $61.63${\tiny$\,\pm$14.90} & $0.54${\tiny$\,\pm$0.19} \\
Head & es & \gIII{$\mathbf{0.62}^{*}${\tiny$\,\pm$0.18}} & \gI{$0.72${\tiny$\,\pm$0.14}} & \gIII{$0.27${\tiny$\,\pm$0.27}} & \gII{$63.07${\tiny$\,\pm$16.66}} & \gIII{$\mathbf{0.59}^{**}${\tiny$\,\pm$0.19}} \\
\midrule[0.1pt]
Long & it & $0.54${\tiny$\,\pm$0.16} & $0.71${\tiny$\,\pm$0.14} & $0.15${\tiny$\,\pm$0.20} & $56.81${\tiny$\,\pm$14.30} & $0.50${\tiny$\,\pm$0.18} \\
Head & it & \gIII{$\mathbf{0.59}^{**}${\tiny$\,\pm$0.16}} & \gII{$0.73${\tiny$\,\pm$0.14}} & \gIII{$0.17${\tiny$\,\pm$0.21}} & \gII{$58.57${\tiny$\,\pm$15.06}} & \gIII{$0.52${\tiny$\,\pm$0.19}} \\
\midrule
\multicolumn{7}{c}{\textbf{Qwen-7B}} \\
\midrule
Long & en & $0.66${\tiny$\,\pm$0.16} & $0.77${\tiny$\,\pm$0.10} & $0.30${\tiny$\,\pm$0.26} & $68.17${\tiny$\,\pm$15.48} & $0.63${\tiny$\,\pm$0.19} \\
Head & en & \gIII{$\mathbf{0.71}^{***}${\tiny$\,\pm$0.14}} & \gII{$0.79${\tiny$\,\pm$0.08}} & \gIII{$0.36${\tiny$\,\pm$0.29}} & \gII{$71.31${\tiny$\,\pm$16.16}} & \gIII{$0.67${\tiny$\,\pm$0.19}} \\
\midrule[0.1pt]
Long & es & $0.58${\tiny$\,\pm$0.17} & $0.72${\tiny$\,\pm$0.13} & $0.23${\tiny$\,\pm$0.23} & $61.78${\tiny$\,\pm$14.14} & $0.57${\tiny$\,\pm$0.19} \\
Head & es & \gIII{$\mathbf{0.62}^{*}${\tiny$\,\pm$0.16}} & \gII{$0.73${\tiny$\,\pm$0.13}} & \gIII{$0.28${\tiny$\,\pm$0.25}} & \gII{$64.18${\tiny$\,\pm$15.46}} & \gIII{$0.61${\tiny$\,\pm$0.20}} \\
\midrule[0.1pt]
Long & it & $0.44${\tiny$\,\pm$0.25} & $0.57${\tiny$\,\pm$0.23} & $0.11${\tiny$\,\pm$0.20} & $48.70${\tiny$\,\pm$19.74} & $0.50${\tiny$\,\pm$0.19} \\
Head & it & \gIII{$\mathbf{0.52}^{**}${\tiny$\,\pm$0.19}} & \gIII{$\mathbf{0.65}^{**}${\tiny$\,\pm$0.18}} & \gIII{$0.13${\tiny$\,\pm$0.19}} & \gIII{$\mathbf{55.12}^{***}${\tiny$\,\pm$16.47}} & \gIII{$0.53${\tiny$\,\pm$0.17}} \\
\bottomrule
\addlinespace[4pt]
\multicolumn{7}{c}{\tiny \legendbetter\ Head better than Long-tail \quad \legendworse\ Head worse than Long-tail \quad $^{*}p<0.05$, $^{**}p<0.01$, $^{***}p<0.001$ (Holm-adjusted)} \\
\end{tabular}
\caption{Long-tail versus Head entities on TailNLG (zero-shot), scored against the gold references using one generation drawn at random (fixed seed) among the three produced for each input. Within each language, the two independent entity groups are compared with two-sided Mann--Whitney U tests, Holm-corrected within each metric across the six models and three languages. $^{*}p<0.05$, $^{**}p<0.01$, $^{***}p<0.001$ (Holm-adjusted). Cell color encodes the relative change of Head with respect to Long-tail. Cells report the mean, with the standard deviation in smaller font.}
\label{tab:type_by_language_all-random}
\end{table*}

\clearpage

\section{Few-shot Full Results}
\label{app:fewshot}

This Appendix reports the comparison between zero-shot and few-shot prompting for all six models (Table~\ref{tab:zero_vs_few-random}), the gap between long-tail and head entities in the two settings (Table~\ref{tab:fewshot-gap-all}), and the long-tail vs.\ head comparison in the few-shot setting (Table~\ref{tab:type_by_language_fewshot_all-random}). Across the six models, the reduction of the gap is significant only for Qwen-7B in Italian and for Llama-3B in Spanish (BERTScore$_r$ and BLEURT).

\begin{table*}[]
\centering
\scriptsize
\setlength{\tabcolsep}{3pt}
\renewcommand{\arraystretch}{0.90}
\begin{tabular}{lllccccc}
\toprule
Model & Type & Method & B$_r$ $\uparrow$ & BLEURT $\uparrow$ & BLEU $\uparrow$ & chrF++ $\uparrow$ & RL $\uparrow$ \\
\midrule
\multirow{4}{*}{Llama-3B} & \multirow{2}{*}{Long-tail} & Zero-shot & $0.54${\tiny$\,\pm$0.14} & $0.62${\tiny$\,\pm$0.13} & $0.19${\tiny$\,\pm$0.16} & $55.61${\tiny$\,\pm$12.91} & $0.53${\tiny$\,\pm$0.15} \\
 &  & Few-shot & \gIII{$\mathbf{0.64}^{***}${\tiny$\,\pm$0.14}} & \gIII{$\mathbf{0.75}^{***}${\tiny$\,\pm$0.10}} & \gIII{$\mathbf{0.26}^{***}${\tiny$\,\pm$0.19}} & \gIII{$\mathbf{62.31}^{***}${\tiny$\,\pm$12.15}} & \gIII{$\mathbf{0.58}^{***}${\tiny$\,\pm$0.16}} \\
\cmidrule{2-8}
 & \multirow{2}{*}{Head} & Zero-shot & $0.60${\tiny$\,\pm$0.12} & $0.68${\tiny$\,\pm$0.11} & $0.22${\tiny$\,\pm$0.17} & $59.14${\tiny$\,\pm$12.47} & $0.57${\tiny$\,\pm$0.14} \\
 &  & Few-shot & \gIII{$\mathbf{0.68}^{***}${\tiny$\,\pm$0.11}} & \gIII{$\mathbf{0.77}^{***}${\tiny$\,\pm$0.09}} & \gIII{$\mathbf{0.31}^{***}${\tiny$\,\pm$0.19}} & \gIII{$\mathbf{64.77}^{***}${\tiny$\,\pm$12.56}} & \gIII{$\mathbf{0.61}^{***}${\tiny$\,\pm$0.14}} \\
\midrule
\multirow{4}{*}{Llama-8B} & \multirow{2}{*}{Long-tail} & Zero-shot & $0.52${\tiny$\,\pm$0.16} & $0.65${\tiny$\,\pm$0.12} & $0.21${\tiny$\,\pm$0.16} & $58.41${\tiny$\,\pm$12.24} & $0.55${\tiny$\,\pm$0.15} \\
 &  & Few-shot & \gIII{$\mathbf{0.67}^{***}${\tiny$\,\pm$0.14}} & \gIII{$\mathbf{0.77}^{***}${\tiny$\,\pm$0.10}} & \gIII{$\mathbf{0.30}^{***}${\tiny$\,\pm$0.20}} & \gIII{$\mathbf{65.89}^{***}${\tiny$\,\pm$11.85}} & \gIII{$\mathbf{0.61}^{***}${\tiny$\,\pm$0.16}} \\
\cmidrule{2-8}
 & \multirow{2}{*}{Head} & Zero-shot & $0.58${\tiny$\,\pm$0.14} & $0.69${\tiny$\,\pm$0.11} & $0.26${\tiny$\,\pm$0.18} & $61.81${\tiny$\,\pm$12.01} & $0.58${\tiny$\,\pm$0.14} \\
 &  & Few-shot & \gIII{$\mathbf{0.71}^{***}${\tiny$\,\pm$0.11}} & \gIII{$\mathbf{0.80}^{***}${\tiny$\,\pm$0.08}} & \gIII{$\mathbf{0.34}^{***}${\tiny$\,\pm$0.20}} & \gIII{$\mathbf{68.06}^{***}${\tiny$\,\pm$12.22}} & \gIII{$\mathbf{0.64}^{***}${\tiny$\,\pm$0.14}} \\
\midrule
\multirow{4}{*}{Gemma-4B} & \multirow{2}{*}{Long-tail} & Zero-shot & $0.59${\tiny$\,\pm$0.13} & $0.73${\tiny$\,\pm$0.09} & $0.23${\tiny$\,\pm$0.18} & $62.70${\tiny$\,\pm$11.76} & $0.55${\tiny$\,\pm$0.16} \\
 &  & Few-shot & \gIII{$\mathbf{0.67}^{***}${\tiny$\,\pm$0.13}} & \gIII{$\mathbf{0.78}^{***}${\tiny$\,\pm$0.09}} & \gIII{$\mathbf{0.30}^{***}${\tiny$\,\pm$0.21}} & \gIII{$\mathbf{66.88}^{***}${\tiny$\,\pm$12.08}} & \gIII{$\mathbf{0.61}^{***}${\tiny$\,\pm$0.16}} \\
\cmidrule{2-8}
 & \multirow{2}{*}{Head} & Zero-shot & $0.63${\tiny$\,\pm$0.12} & $0.75${\tiny$\,\pm$0.09} & $0.27${\tiny$\,\pm$0.17} & $64.39${\tiny$\,\pm$11.21} & $0.58${\tiny$\,\pm$0.14} \\
 &  & Few-shot & \gIII{$\mathbf{0.71}^{***}${\tiny$\,\pm$0.11}} & \gIII{$\mathbf{0.80}^{***}${\tiny$\,\pm$0.08}} & \gIII{$\mathbf{0.34}^{***}${\tiny$\,\pm$0.20}} & \gIII{$\mathbf{68.25}^{***}${\tiny$\,\pm$12.01}} & \gIII{$\mathbf{0.64}^{***}${\tiny$\,\pm$0.14}} \\
\midrule
\multirow{4}{*}{Gemma-12B} & \multirow{2}{*}{Long-tail} & Zero-shot & $0.64${\tiny$\,\pm$0.12} & $0.79${\tiny$\,\pm$0.08} & $0.28${\tiny$\,\pm$0.19} & $66.83${\tiny$\,\pm$10.72} & $0.59${\tiny$\,\pm$0.15} \\
 &  & Few-shot & \gIII{$\mathbf{0.69}^{***}${\tiny$\,\pm$0.12}} & \gII{$\mathbf{0.81}^{***}${\tiny$\,\pm$0.08}} & \gIII{$\mathbf{0.35}^{***}${\tiny$\,\pm$0.20}} & \gII{$\mathbf{69.62}^{***}${\tiny$\,\pm$11.61}} & \gIII{$\mathbf{0.65}^{***}${\tiny$\,\pm$0.16}} \\
\cmidrule{2-8}
 & \multirow{2}{*}{Head} & Zero-shot & $0.68${\tiny$\,\pm$0.11} & $0.79${\tiny$\,\pm$0.08} & $0.31${\tiny$\,\pm$0.19} & $67.89${\tiny$\,\pm$11.02} & $0.62${\tiny$\,\pm$0.14} \\
 &  & Few-shot & \gIII{$\mathbf{0.73}^{***}${\tiny$\,\pm$0.10}} & \gII{$\mathbf{0.82}^{***}${\tiny$\,\pm$0.07}} & \gIII{$\mathbf{0.37}^{***}${\tiny$\,\pm$0.20}} & \gII{$\mathbf{70.03}^{***}${\tiny$\,\pm$11.67}} & \gIII{$\mathbf{0.67}^{***}${\tiny$\,\pm$0.14}} \\
\midrule
\multirow{4}{*}{Qwen-3B} & \multirow{2}{*}{Long-tail} & Zero-shot & $0.52${\tiny$\,\pm$0.15} & $0.68${\tiny$\,\pm$0.11} & $0.18${\tiny$\,\pm$0.16} & $56.87${\tiny$\,\pm$12.22} & $0.52${\tiny$\,\pm$0.15} \\
 &  & Few-shot & \gIII{$\mathbf{0.65}^{***}${\tiny$\,\pm$0.13}} & \gIII{$\mathbf{0.76}^{***}${\tiny$\,\pm$0.09}} & \gIII{$\mathbf{0.27}^{***}${\tiny$\,\pm$0.19}} & \gIII{$\mathbf{64.13}^{***}${\tiny$\,\pm$11.24}} & \gIII{$\mathbf{0.59}^{***}${\tiny$\,\pm$0.15}} \\
\cmidrule{2-8}
 & \multirow{2}{*}{Head} & Zero-shot & $0.56${\tiny$\,\pm$0.14} & $0.69${\tiny$\,\pm$0.10} & $0.21${\tiny$\,\pm$0.17} & $58.61${\tiny$\,\pm$12.64} & $0.56${\tiny$\,\pm$0.15} \\
 &  & Few-shot & \gIII{$\mathbf{0.69}^{***}${\tiny$\,\pm$0.11}} & \gIII{$\mathbf{0.77}^{***}${\tiny$\,\pm$0.09}} & \gIII{$\mathbf{0.30}^{***}${\tiny$\,\pm$0.19}} & \gIII{$\mathbf{66.29}^{***}${\tiny$\,\pm$11.28}} & \gIII{$\mathbf{0.63}^{***}${\tiny$\,\pm$0.13}} \\
\midrule
\multirow{4}{*}{Qwen-7B} & \multirow{2}{*}{Long-tail} & Zero-shot & $0.56${\tiny$\,\pm$0.15} & $0.69${\tiny$\,\pm$0.12} & $0.21${\tiny$\,\pm$0.17} & $59.55${\tiny$\,\pm$12.06} & $0.57${\tiny$\,\pm$0.15} \\
 &  & Few-shot & \gIII{$\mathbf{0.67}^{***}${\tiny$\,\pm$0.13}} & \gIII{$\mathbf{0.78}^{***}${\tiny$\,\pm$0.08}} & \gIII{$\mathbf{0.30}^{***}${\tiny$\,\pm$0.21}} & \gIII{$\mathbf{67.44}^{***}${\tiny$\,\pm$11.38}} & \gIII{$\mathbf{0.61}^{***}${\tiny$\,\pm$0.16}} \\
\cmidrule{2-8}
 & \multirow{2}{*}{Head} & Zero-shot & $0.62${\tiny$\,\pm$0.11} & $0.73${\tiny$\,\pm$0.09} & $0.26${\tiny$\,\pm$0.17} & $63.54${\tiny$\,\pm$11.23} & $0.61${\tiny$\,\pm$0.14} \\
 &  & Few-shot & \gIII{$\mathbf{0.71}^{***}${\tiny$\,\pm$0.11}} & \gIII{$\mathbf{0.80}^{***}${\tiny$\,\pm$0.08}} & \gIII{$\mathbf{0.33}^{***}${\tiny$\,\pm$0.19}} & \gIII{$\mathbf{68.32}^{***}${\tiny$\,\pm$11.19}} & \gIII{$\mathbf{0.64}^{***}${\tiny$\,\pm$0.14}} \\
\bottomrule
\addlinespace[4pt]
\multicolumn{8}{c}{\tiny \legendbetter\ Few-shot better than Zero-shot \quad \legendworse\ Few-shot worse than Zero-shot \quad $^{*}p<0.05$, $^{**}p<0.01$, $^{***}p<0.001$ (Holm-adjusted)} \\
\end{tabular}
\caption{Zero-shot versus Few-shot prompting on TailNLG by model and entity type, using one generation drawn at random (fixed seed) among the three produced for each input. The three languages of each data unit are averaged and the two settings are compared with paired two-sided Wilcoxon signed-rank tests, Holm-corrected within each metric across models and entity types. Cells report the mean, with the standard deviation of the per-data-unit averages in smaller font.}
\label{tab:zero_vs_few-random}
\end{table*}

\begin{table*}[t]
\centering
\scriptsize
\setlength{\tabcolsep}{3.5pt}
\begin{tabular}{lcccccccccc}
\toprule
 & \multicolumn{2}{c}{BERTScore$_r$} & \multicolumn{2}{c}{BLEURT} & \multicolumn{2}{c}{BLEU} & \multicolumn{2}{c}{chrF++} & \multicolumn{2}{c}{ROUGE$_L$} \\
\cmidrule(lr){2-3}\cmidrule(lr){4-5}\cmidrule(lr){6-7}\cmidrule(lr){8-9}\cmidrule(lr){10-11}
Lang & Zero & Few & Zero & Few & Zero & Few & Zero & Few & Zero & Few \\
\midrule
\multicolumn{11}{c}{\textbf{Llama-3B}} \\
\midrule
en & 0.04 & \gI{0.04} & 0.02 & \neutral{0.02} & 0.03 & \rIII{0.04} & 1.68 & \neutral{1.90} & 0.01 & \rI{0.01} \\
es & 0.10 & \gIII{$\mathbf{0.05}^{*}$} & 0.09 & \gIII{$\mathbf{0.03}^{*}$} & 0.04 & \rIII{0.07} & 6.57 & \gIII{3.93} & 0.07 & \gII{0.05} \\
it & 0.05 & \gI{0.04} & 0.04 & \gII{0.03} & 0.02 & \rIII{0.04} & 2.33 & \gI{1.58} & 0.03 & \gI{0.02} \\
\midrule
\multicolumn{11}{c}{\textbf{Llama-8B}} \\
\midrule
en & 0.05 & \gI{0.04} & 0.02 & \gI{0.01} & 0.04 & \gII{0.03} & 2.18 & \gI{1.33} & 0.03 & \gII{0.01} \\
es & 0.09 & \gII{0.07} & 0.06 & \gII{0.04} & 0.08 & \rI{0.08} & 4.99 & \gI{4.41} & 0.07 & \gII{0.06} \\
it & 0.03 & \rI{0.04} & 0.02 & \rI{0.02} & 0.01 & \neutral{0.01} & 3.04 & \gII{0.77} & 0.01 & \rI{0.02} \\
\midrule
\multicolumn{11}{c}{\textbf{Gemma-4B}} \\
\midrule
en & 0.04 & \rII{0.05} & 0.01 & \rI{0.03} & 0.03 & \rII{0.04} & 1.81 & \rI{2.62} & 0.02 & \rII{0.04} \\
es & 0.06 & \gII{0.05} & 0.03 & \gI{0.02} & 0.08 & \gIII{0.06} & 4.12 & \gII{2.12} & 0.06 & \gII{0.04} \\
it & 0.02 & \rII{0.04} & 0.00 & \rI{0.01} & $-$0.01 & \gIII{0.00} & $-$0.87 & \neutral{$-$0.61} & 0.02 & \gI{0.01} \\
\midrule
\multicolumn{11}{c}{\textbf{Gemma-12B}} \\
\midrule
en & 0.04 & \rI{0.05} & 0.02 & \neutral{0.02} & 0.06 & \gIII{0.04} & 2.87 & \gI{2.46} & 0.03 & \rI{0.04} \\
es & 0.03 & \gI{0.03} & 0.01 & \gI{0.00} & 0.03 & \rII{0.04} & 1.24 & \gI{0.77} & 0.03 & \gI{0.03} \\
it & 0.03 & \rI{0.03} & 0.00 & \neutral{$-$0.01} & $-$0.01 & \rIII{$-$0.03} & $-$0.92 & \rI{$-$2.00} & 0.01 & \neutral{$-$0.01} \\
\midrule
\multicolumn{11}{c}{\textbf{Qwen-3B}} \\
\midrule
en & 0.03 & \rII{0.05} & 0.01 & \rI{0.02} & 0.03 & \rIII{0.05} & 2.00 & \rII{3.13} & 0.04 & \neutral{0.04} \\
es & 0.04 & \neutral{0.04} & 0.01 & \neutral{0.01} & 0.04 & \rII{0.05} & 1.44 & \rI{2.31} & 0.05 & \gI{0.04} \\
it & 0.05 & \gI{0.04} & 0.02 & \gI{0.00} & 0.02 & \rI{0.02} & 1.76 & \gI{1.02} & 0.03 & \rI{0.04} \\
\midrule
\multicolumn{11}{c}{\textbf{Qwen-7B}} \\
\midrule
en & 0.05 & \gI{0.05} & 0.02 & \gI{0.02} & 0.06 & \gII{0.05} & 3.14 & \gII{1.60} & 0.04 & \gI{0.03} \\
es & 0.04 & \neutral{0.04} & 0.02 & \gI{0.01} & 0.05 & \gIII{0.04} & 2.39 & \gII{0.68} & 0.04 & \gI{0.03} \\
it & 0.09 & \gIII{$\mathbf{0.03}^{*}$} & 0.08 & \gIII{$\mathbf{0.02}^{*}$} & 0.02 & \gIII{0.01} & 6.42 & \gIII{$\mathbf{0.35}^{***}$} & 0.03 & \gI{0.02} \\
\bottomrule
\addlinespace[4pt]
\multicolumn{11}{c}{\tiny \legendbetter\ Gap decreases \quad \legendworse\ Gap increases \quad $^{*}p<0.05$, $^{**}p<0.01$, $^{***}p<0.001$ (Holm-adjusted)} \\
\end{tabular}
\caption{Gap between Head and Long-tail entities (mean Head score minus mean Long-tail score; positive values favour Head) on TailNLG in the zero-shot and few-shot settings. The change of the gap is tested by comparing, with two-sided Mann--Whitney U tests, the improvement from zero-shot to few-shot of Long-tail and Head data units; stars on the few-shot gap mark a significant change, Holm-corrected within each metric across the six models and three languages. $^{*}p<0.05$, $^{**}p<0.01$, $^{***}p<0.001$ (Holm-adjusted).}
\label{tab:fewshot-gap-all}
\end{table*}

\begin{table*}[]
\centering
\scriptsize
\setlength{\tabcolsep}{3pt}
\renewcommand{\arraystretch}{0.90}
\begin{tabular}{llccccc}
\toprule
Type & Lang & B$_r$ $\uparrow$ & BLEURT $\uparrow$ & BLEU $\uparrow$ & chrF++ $\uparrow$ & RL $\uparrow$ \\
\midrule
\multicolumn{7}{c}{\textbf{Llama-3B}} \\
\midrule
Long & en & $0.65${\tiny$\,\pm$0.16} & $0.75${\tiny$\,\pm$0.12} & $0.30${\tiny$\,\pm$0.27} & $66.21${\tiny$\,\pm$16.96} & $0.64${\tiny$\,\pm$0.20} \\
Head & en & \gIII{$\mathbf{0.69}^{*}${\tiny$\,\pm$0.15}} & \gII{$0.77${\tiny$\,\pm$0.10}} & \gIII{$0.34${\tiny$\,\pm$0.28}} & \gII{$68.11${\tiny$\,\pm$17.84}} & \gI{$0.65${\tiny$\,\pm$0.19}} \\
\midrule[0.1pt]
Long & es & $0.67${\tiny$\,\pm$0.16} & $0.75${\tiny$\,\pm$0.13} & $0.26${\tiny$\,\pm$0.26} & $62.12${\tiny$\,\pm$15.19} & $0.57${\tiny$\,\pm$0.19} \\
Head & es & \gIII{$\mathbf{0.71}^{**}${\tiny$\,\pm$0.15}} & \gII{$0.78${\tiny$\,\pm$0.11}} & \gIII{$\mathbf{0.33}^{*}${\tiny$\,\pm$0.27}} & \gIII{$\mathbf{66.05}^{*}${\tiny$\,\pm$16.02}} & \gIII{$\mathbf{0.62}^{*}${\tiny$\,\pm$0.18}} \\
\midrule[0.1pt]
Long & it & $0.61${\tiny$\,\pm$0.18} & $0.74${\tiny$\,\pm$0.15} & $0.21${\tiny$\,\pm$0.26} & $58.59${\tiny$\,\pm$16.99} & $0.53${\tiny$\,\pm$0.21} \\
Head & it & \gIII{$\mathbf{0.65}^{*}${\tiny$\,\pm$0.15}} & \gII{$0.76${\tiny$\,\pm$0.13}} & \gIII{$0.25${\tiny$\,\pm$0.25}} & \gII{$60.17${\tiny$\,\pm$17.57}} & \gII{$0.56${\tiny$\,\pm$0.20}} \\
\midrule
\multicolumn{7}{c}{\textbf{Llama-8B}} \\
\midrule
Long & en & $0.68${\tiny$\,\pm$0.15} & $0.78${\tiny$\,\pm$0.10} & $0.35${\tiny$\,\pm$0.27} & $70.11${\tiny$\,\pm$15.95} & $0.66${\tiny$\,\pm$0.19} \\
Head & en & \gIII{$\mathbf{0.71}^{*}${\tiny$\,\pm$0.15}} & \gI{$0.79${\tiny$\,\pm$0.09}} & \gIII{$0.38${\tiny$\,\pm$0.28}} & \gI{$71.44${\tiny$\,\pm$17.36}} & \gII{$0.68${\tiny$\,\pm$0.19}} \\
\midrule[0.1pt]
Long & es & $0.68${\tiny$\,\pm$0.17} & $0.76${\tiny$\,\pm$0.14} & $0.29${\tiny$\,\pm$0.28} & $64.06${\tiny$\,\pm$15.89} & $0.59${\tiny$\,\pm$0.21} \\
Head & es & \gIII{$\mathbf{0.75}^{***}${\tiny$\,\pm$0.15}} & \gII{$\mathbf{0.80}^{*}${\tiny$\,\pm$0.11}} & \gIII{$\mathbf{0.37}^{**}${\tiny$\,\pm$0.29}} & \gIII{$\mathbf{68.47}^{**}${\tiny$\,\pm$16.58}} & \gIII{$\mathbf{0.65}^{*}${\tiny$\,\pm$0.19}} \\
\midrule[0.1pt]
Long & it & $0.64${\tiny$\,\pm$0.18} & $0.78${\tiny$\,\pm$0.13} & $0.26${\tiny$\,\pm$0.28} & $63.50${\tiny$\,\pm$16.17} & $0.57${\tiny$\,\pm$0.21} \\
Head & it & \gIII{$\mathbf{0.68}^{*}${\tiny$\,\pm$0.15}} & \gII{$0.80${\tiny$\,\pm$0.12}} & \gIII{$0.27${\tiny$\,\pm$0.26}} & \gI{$64.27${\tiny$\,\pm$16.59}} & \gII{$0.60${\tiny$\,\pm$0.19}} \\
\midrule
\multicolumn{7}{c}{\textbf{Gemma-4B}} \\
\midrule
Long & en & $0.66${\tiny$\,\pm$0.15} & $0.77${\tiny$\,\pm$0.10} & $0.31${\tiny$\,\pm$0.26} & $68.59${\tiny$\,\pm$15.70} & $0.64${\tiny$\,\pm$0.19} \\
Head & en & \gIII{$\mathbf{0.71}^{***}${\tiny$\,\pm$0.14}} & \gII{$\mathbf{0.79}^{**}${\tiny$\,\pm$0.09}} & \gIII{$0.35${\tiny$\,\pm$0.27}} & \gII{$71.21${\tiny$\,\pm$15.73}} & \gIII{$0.68${\tiny$\,\pm$0.19}} \\
\midrule[0.1pt]
Long & es & $0.69${\tiny$\,\pm$0.17} & $0.79${\tiny$\,\pm$0.11} & $0.32${\tiny$\,\pm$0.29} & $67.07${\tiny$\,\pm$15.60} & $0.60${\tiny$\,\pm$0.21} \\
Head & es & \gIII{$\mathbf{0.75}^{***}${\tiny$\,\pm$0.15}} & \gII{$\mathbf{0.81}^{*}${\tiny$\,\pm$0.11}} & \gIII{$0.37${\tiny$\,\pm$0.29}} & \gII{$69.19${\tiny$\,\pm$16.68}} & \gIII{$0.64${\tiny$\,\pm$0.20}} \\
\midrule[0.1pt]
Long & it & $0.64${\tiny$\,\pm$0.17} & $0.79${\tiny$\,\pm$0.12} & $0.29${\tiny$\,\pm$0.29} & $64.98${\tiny$\,\pm$16.91} & $0.58${\tiny$\,\pm$0.22} \\
Head & it & \gIII{$\mathbf{0.68}^{**}${\tiny$\,\pm$0.14}} & \gI{$0.80${\tiny$\,\pm$0.12}} & \neutral{$0.29${\tiny$\,\pm$0.26}} & \rI{$64.37${\tiny$\,\pm$16.58}} & \gII{$0.59${\tiny$\,\pm$0.19}} \\
\midrule
\multicolumn{7}{c}{\textbf{Gemma-12B}} \\
\midrule
Long & en & $0.68${\tiny$\,\pm$0.16} & $0.79${\tiny$\,\pm$0.10} & $0.34${\tiny$\,\pm$0.28} & $70.24${\tiny$\,\pm$16.37} & $0.66${\tiny$\,\pm$0.21} \\
Head & en & \gIII{$\mathbf{0.73}^{**}${\tiny$\,\pm$0.14}} & \gII{$0.81${\tiny$\,\pm$0.09}} & \gIII{$0.39${\tiny$\,\pm$0.30}} & \gII{$72.70${\tiny$\,\pm$16.67}} & \gIII{$0.70${\tiny$\,\pm$0.19}} \\
\midrule[0.1pt]
Long & es & $0.74${\tiny$\,\pm$0.16} & $0.83${\tiny$\,\pm$0.10} & $0.37${\tiny$\,\pm$0.31} & $70.34${\tiny$\,\pm$15.65} & $0.64${\tiny$\,\pm$0.21} \\
Head & es & \gII{$\mathbf{0.77}^{*}${\tiny$\,\pm$0.15}} & \neutral{$0.83${\tiny$\,\pm$0.10}} & \gIII{$0.42${\tiny$\,\pm$0.30}} & \gI{$71.11${\tiny$\,\pm$17.17}} & \gII{$0.67${\tiny$\,\pm$0.21}} \\
\midrule[0.1pt]
Long & it & $0.66${\tiny$\,\pm$0.16} & $0.83${\tiny$\,\pm$0.10} & $0.34${\tiny$\,\pm$0.31} & $68.28${\tiny$\,\pm$17.32} & $0.63${\tiny$\,\pm$0.22} \\
Head & it & \gIII{$\mathbf{0.69}^{*}${\tiny$\,\pm$0.14}} & \rI{$0.82${\tiny$\,\pm$0.11}} & \rIII{$0.31${\tiny$\,\pm$0.28}} & \rII{$66.28${\tiny$\,\pm$16.28}} & \rI{$0.63${\tiny$\,\pm$0.19}} \\
\midrule
\multicolumn{7}{c}{\textbf{Qwen-3B}} \\
\midrule
Long & en & $0.64${\tiny$\,\pm$0.15} & $0.76${\tiny$\,\pm$0.10} & $0.30${\tiny$\,\pm$0.26} & $67.03${\tiny$\,\pm$15.00} & $0.63${\tiny$\,\pm$0.18} \\
Head & en & \gIII{$\mathbf{0.69}^{***}${\tiny$\,\pm$0.16}} & \gII{$0.77${\tiny$\,\pm$0.11}} & \gIII{$0.35${\tiny$\,\pm$0.28}} & \gII{$70.16${\tiny$\,\pm$16.68}} & \gIII{$0.67${\tiny$\,\pm$0.19}} \\
\midrule[0.1pt]
Long & es & $0.69${\tiny$\,\pm$0.16} & $0.78${\tiny$\,\pm$0.12} & $0.31${\tiny$\,\pm$0.28} & $66.37${\tiny$\,\pm$15.53} & $0.60${\tiny$\,\pm$0.21} \\
Head & es & \gIII{$\mathbf{0.74}^{**}${\tiny$\,\pm$0.15}} & \gI{$0.80${\tiny$\,\pm$0.12}} & \gIII{$0.36${\tiny$\,\pm$0.29}} & \gII{$68.67${\tiny$\,\pm$15.77}} & \gIII{$0.65${\tiny$\,\pm$0.19}} \\
\midrule[0.1pt]
Long & it & $0.60${\tiny$\,\pm$0.18} & $0.74${\tiny$\,\pm$0.14} & $0.19${\tiny$\,\pm$0.24} & $59.00${\tiny$\,\pm$16.27} & $0.53${\tiny$\,\pm$0.20} \\
Head & it & \gIII{$\mathbf{0.64}^{*}${\tiny$\,\pm$0.15}} & \rI{$0.73${\tiny$\,\pm$0.16}} & \gIII{$0.21${\tiny$\,\pm$0.23}} & \gI{$60.02${\tiny$\,\pm$15.00}} & \gIII{$0.56${\tiny$\,\pm$0.18}} \\
\midrule
\multicolumn{7}{c}{\textbf{Qwen-7B}} \\
\midrule
Long & en & $0.67${\tiny$\,\pm$0.15} & $0.78${\tiny$\,\pm$0.09} & $0.33${\tiny$\,\pm$0.27} & $70.21${\tiny$\,\pm$15.46} & $0.65${\tiny$\,\pm$0.20} \\
Head & en & \gIII{$\mathbf{0.72}^{**}${\tiny$\,\pm$0.15}} & \gII{$0.80${\tiny$\,\pm$0.09}} & \gIII{$0.38${\tiny$\,\pm$0.29}} & \gII{$71.81${\tiny$\,\pm$16.22}} & \gII{$0.68${\tiny$\,\pm$0.19}} \\
\midrule[0.1pt]
Long & es & $0.71${\tiny$\,\pm$0.16} & $0.80${\tiny$\,\pm$0.11} & $0.32${\tiny$\,\pm$0.29} & $68.51${\tiny$\,\pm$15.00} & $0.61${\tiny$\,\pm$0.20} \\
Head & es & \gIII{$\mathbf{0.74}^{*}${\tiny$\,\pm$0.15}} & \gI{$0.81${\tiny$\,\pm$0.11}} & \gIII{$0.36${\tiny$\,\pm$0.27}} & \gI{$69.19${\tiny$\,\pm$15.44}} & \gIII{$0.64${\tiny$\,\pm$0.19}} \\
\midrule[0.1pt]
Long & it & $0.63${\tiny$\,\pm$0.16} & $0.78${\tiny$\,\pm$0.11} & $0.24${\tiny$\,\pm$0.26} & $63.61${\tiny$\,\pm$15.09} & $0.57${\tiny$\,\pm$0.20} \\
Head & it & \gIII{$\mathbf{0.67}^{*}${\tiny$\,\pm$0.15}} & \gII{$\mathbf{0.79}^{*}${\tiny$\,\pm$0.11}} & \gII{$0.25${\tiny$\,\pm$0.26}} & \gI{$63.96${\tiny$\,\pm$15.67}} & \gII{$0.60${\tiny$\,\pm$0.19}} \\
\bottomrule
\addlinespace[4pt]
\multicolumn{7}{c}{\tiny \legendbetter\ Head better than Long-tail \quad \legendworse\ Head worse than Long-tail \quad $^{*}p<0.05$, $^{**}p<0.01$, $^{***}p<0.001$ (Holm-adjusted)} \\
\end{tabular}
\caption{Long-tail versus Head entities on TailNLG (few-shot), scored against the gold references using one generation drawn at random (fixed seed) among the three produced for each input. Within each language, the two independent entity groups are compared with two-sided Mann--Whitney U tests, Holm-corrected within each metric across the six models and three languages. $^{*}p<0.05$, $^{**}p<0.01$, $^{***}p<0.001$ (Holm-adjusted). Cells report the mean, with the standard deviation in smaller font.}
\label{tab:type_by_language_fewshot_all-random}
\end{table*}

\clearpage

\section{LLMs Used for RDF-to-Text}
\label{app:experimental_setup}

Experiments were conducted on a server with two Intel Xeon Gold 5418Y CPUs (48 physical cores each, 96 threads total), approximately 504\,GB of RAM, and two NVIDIA L40 GPUs with $\sim$46\,GB of VRAM each. Table \ref{tab:llms_used} shows all the LLMs used in this work with their Hugging Face link.

\begin{table*}[H]
    \centering
    \small
    \begin{tabular}{ll}
    \toprule
    \textbf{Model} & \textbf{Link} \\
    \midrule
    
    Llama-3.2-3B-Instruct & \url{https://huggingface.co/meta-llama/Llama-3.2-3B-Instruct} \\
    Llama-3.1-8B-Instruct & \url{https://huggingface.co/meta-llama/Llama-3.1-8B-Instruct} \\
    Qwen2.5-3B-Instruct & \url{https://huggingface.co/Qwen/Qwen2.5-3B-Instruct} \\
    Qwen2.5-7B-Instruct & \url{https://huggingface.co/Qwen/Qwen2.5-7B-Instruct} \\
    Gemma-3-4b-it & \url{https://huggingface.co/google/Gemma-3-4b-it} \\
    Gemma-3-12b-it & \url{https://huggingface.co/google/Gemma-3-12b-it} \\

    \bottomrule
    \end{tabular}
    \caption{Model Links.}
    \label{tab:llms_used}
\end{table*}

\printcredits

\
\bibliographystyle{cas-model2-names}

\bibliography{cas-refs}

\end{document}